\documentclass{article}
\usepackage{iclr2027_conference,times}

\usepackage{amsmath,amsfonts,bm}

\def\eqref#1{equation~\ref{#1}}

\def\1{\bm{1}}

\DeclareMathAlphabet{\mathsfit}{\encodingdefault}{\sfdefault}{m}{sl}
\SetMathAlphabet{\mathsfit}{bold}{\encodingdefault}{\sfdefault}{bx}{n}

\usepackage{hyperref}
\usepackage{url}
\usepackage{graphicx}
\usepackage{amsmath,amssymb}
\usepackage{booktabs}
\usepackage{multirow}
\usepackage{xcolor}
\usepackage{subcaption}
\usepackage{microtype}
\usepackage{enumitem}
\graphicspath{{figures/}}
\hypersetup{colorlinks=true,linkcolor=blue!60!black,citecolor=blue!60!black,urlcolor=blue!60!black}
\newcommand{\metast}{MetaST}
\newcommand{\hcmeta}{HC-Meta}
\newcommand{\mvp}{MVP}
\newcommand{\Rk}{\mathcal{R}}
\newcommand{\Qk}{\mathcal{Q}}

\newcommand{\rev}[1]{{#1}}
\newenvironment{revblock}{}{}
\newcounter{revbasetable}\newcounter{revsubtable}
\newcounter{revbasefigure}\newcounter{revsubfigure}
\newcommand{\revnumbersbegin}{%
  \ifnum\value{revbasetable}=\value{table}\else\setcounter{revbasetable}{\value{table}}\setcounter{revsubtable}{0}\fi
  \ifnum\value{revbasefigure}=\value{figure}\else\setcounter{revbasefigure}{\value{figure}}\setcounter{revsubfigure}{0}\fi
  \setcounter{table}{\value{revsubtable}}\setcounter{figure}{\value{revsubfigure}}%
  \let\revsavedthetable\thetable\let\revsavedtheHtable\theHtable
  \let\revsavedthefigure\thefigure\let\revsavedtheHfigure\theHfigure
  \def\thetable{\arabic{revbasetable}\alph{table}}\def\theHtable{rev.\arabic{revbasetable}.\arabic{table}}%
  \def\thefigure{\arabic{revbasefigure}\alph{figure}}\def\theHfigure{rev.\arabic{revbasefigure}.\arabic{figure}}}
\newcommand{\revnumbersend}{%
  \setcounter{revsubtable}{\value{table}}\setcounter{table}{\value{revbasetable}}%
  \setcounter{revsubfigure}{\value{figure}}\setcounter{figure}{\value{revbasefigure}}%
  \let\thetable\revsavedthetable\let\theHtable\revsavedtheHtable
  \let\thefigure\revsavedthefigure\let\theHfigure\revsavedtheHfigure}
\setlist{nosep,leftmargin=*}

\title{Learning Adaptive Metadata for Generative Space-Time Video Super-Resolution}

\author{Mingzhen Li\textsuperscript{1}, Jiaqi Guo\textsuperscript{1}, Haohong Wang\textsuperscript{2}, Aggelos Katsaggelos\textsuperscript{1}\\
\textsuperscript{1}Department of Electrical and Computer Engineering, Northwestern University\\
Evanston, Illinois, USA\\
\texttt{MingzhenLi2029@u.northwestern.edu}\\
\texttt{\{jiaqi.guo,a-katsaggelos\}@northwestern.edu}\\
\textsuperscript{2}TCL, USA\\
\texttt{haohong.wang@tcl.com}}

\iclrfinalcopy

\begin{document}
\maketitle
\lhead{Preprint}

\begin{abstract}
Space-time video super-resolution (STVSR) reconstructs high-resolution, high-frame-rate video from sparse, degraded pixels, but a generative receiver cannot reliably recover source-specific structure that was never transmitted. We introduce MetaST, a sender–receiver framework that learns what source information to preserve under a shared transmission budget. Pixel anchors and structural metadata compete for the same bytes, valued by their reconstruction benefit to a fixed receiver system. A lightweight Metadata Value Predictor learns these values from offline receiver responses and guides allocation using source and encoder statistics, without sender-side reconstruction. On HC-Meta, a human-centric benchmark with aligned structural representations, reallocating rate to source structure improves Average PSNR by 3.0 dB over the strongest pixel-only baseline at the lossless-anchor reference budget. On the unpruned candidate grid, learned valuation recovers 79.4\% of the oracle allocation gain and reduces regret by 33\% relative to a rate-only predictor. H.264/H.266 and general-video experiments further show how
the useful representation depends on the relative efficiency of pixel and metadata coding. MetaST provides a modular rate–value formulation for learning what to
preserve for a generative receiver.
\end{abstract}

\section{Introduction}
Space-time video super-resolution reconstructs spatial detail and intermediate frames from degraded video. Progress has largely improved the receiver through joint reconstruction networks, continuous representations and generative visual priors \citep{xiang2020zooming,chen2022videoinr,chen2023motif,kim2025bfstvsr,chen2025dove}. The transmission interface usually remains fixed: the sender provides low-resolution, low-frame-rate pixels, and the receiver infers the missing information.

A strong generative receiver changes what is worth transmitting. Coarse observations may suffice for predictable appearance, while missing structural evidence can determine which reconstruction is correct. Two high-quality anchors can leave a fast-moving limb's trajectory ambiguous; preserving its intermediate position may then be more useful than refining those anchors. Human-centric video makes this tension visible: articulated motion and self-occlusion admit multiple plausible reconstructions, while edges, skeletons and body pose preserve different source evidence.

The central question is which information should be preserved for the receiver under a limited budget\rev{.} The answer depends on content and the reconstruction model. Detailed edges may resolve ambiguous motion, compact skeletons may suffice elsewhere, and metadata may be redundant when anchors already constrain the output. Fixed representation priorities miss these differences. Evaluating every candidate with the receiver would reveal its value, but would move expensive reconstruction into the sender's decision loop.

\begin{figure}[t]
\centering
\includegraphics[width=\textwidth]{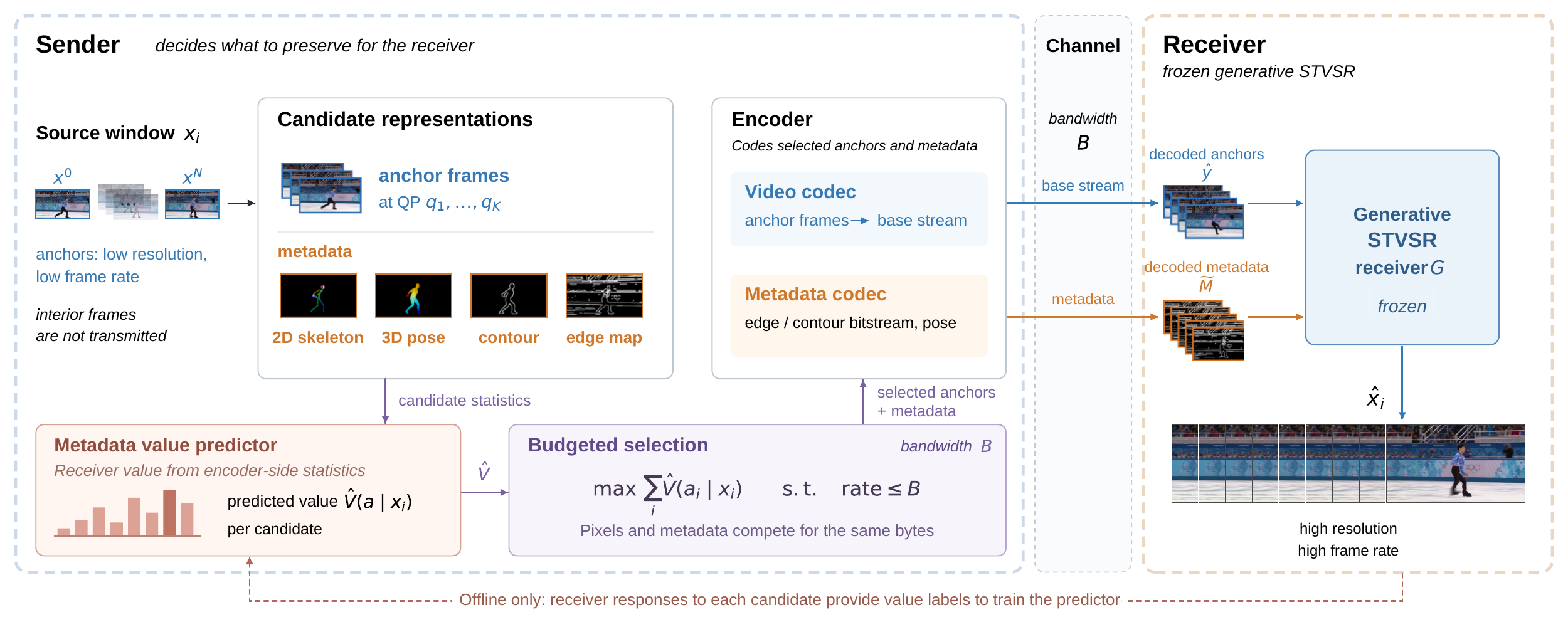}
\caption{\metast{} values candidate actions under a fixed receiver system and selects an allocation under a shared budget. Offline receiver responses supervise value prediction; deployment requires no sender-side reconstruction.}
\label{fig:framework}
\end{figure}

\metast{} addresses this problem through receiver-conditional representation selection (Figure~\ref{fig:framework}). The
sender jointly considers anchor qualities and metadata configurations, assigning each a transmission cost and reconstruction value. A Metadata Value Predictor (\mvp{}) learns these values from offline responses. At deployment, source and encoder statistics suffice to predict candidate values and allocate the sequence budget. The framework supports different video and metadata codecs without changing the allocation objective. When a codec changes, we remeasure its transmission cost and, if the decoded inputs change, re-evaluate the resulting reconstruction quality.

On \hcmeta{}, our evaluation benchmark of aligned structural representations, and on general-video datasets, we show that structural evidence can be more valuable than pixel fidelity. Useful representations vary with content and budget; evaluation on the full candidate grid shows that their value can be predicted without sender-side reconstruction.

\textbf{Our contributions are:}
\begin{itemize}
\item A formulation of generative STVSR transmission that allocates a shared budget to pixel anchors and heterogeneous metadata by their value to a fixed receiver system.
\item A lightweight sender-side value predictor \rev{for receiver-conditional valuation of actions from rate and content descriptors}, coupled with sequence allocation \rev{over} shared anchors, metadata and signalling.
\item \hcmeta{}, with primary representation-selection and value-learning results on the complete unpruned 25-action Cartesian grid, complemented by codec comparisons, coded-stream validation and general-video experiments.
\end{itemize}

\section{Related Work}
\textbf{STVSR and generative restoration.} Joint STVSR networks reconstruct spatial detail and intermediate frames in a unified model \citep{xiang2020zooming,xu2021tmnet}, while continuous formulations support reconstruction at arbitrary spatial and temporal coordinates \citep{chen2022videoinr,chen2023motif,kim2025bfstvsr}. Generative restoration further uses learned priors to recover missing detail \citep{zhou2024upscaleavideo,wang2025seedvr}; DOVE, for example, adapts video diffusion to one-step restoration \citep{chen2025dove}. These approaches motivate our receiver, while leaving open the sender’s choice of information to preserve. We evaluate both joint methods and composed
interpolation–super-resolution pipelines as pixel-only baselines. The Rich Detail Range perspective \citep{wang2026rdr} motivates reconstruction-aware delivery for AI-enhanced displays, where spatial and temporal detail can be reconstructed instead of transmitted directly as pixels.

\textbf{Structural guidance and generative compression.} Structural conditions such as edges and human pose provide explicit spatial or geometric constraints that help diffusion models preserve source layout and motion \citep{zhang2023controlnet,mou2024t2iadapter}. This form of conditioning has been particularly effective for human animation and keyframe interpolation, where appearance alone may not determine articulated motion or intermediate poses \citep{hu2024animateanyone,zhu2024champ,guo2025chki}. In parallel, generative compression uses strong decoder priors to reconstruct perceptually plausible content from learned latents or compact semantic and structural descriptions \citep{mentzer2020hific,lei2023textsketch,careil2024perco}. Transmitted edge maps or downscaled frames also guide generative video super-resolution and frame interpolation \citep{guo2026metavsr,li2027metavfi}; Appendix~\ref{app:related} discusses the differences. \metast{} connects these directions in the STVSR setting: structural guidance is treated as coded source evidence with an explicit byte cost, not as a freely available receiver input. The sender then chooses among heterogeneous metadata and pixel-anchor qualities according to their predicted reconstruction benefit for a fixed generative receiver, allowing the preferred representation to vary with the source content and available budget.

\textbf{Rate allocation and information value.} Classical rate--distortion optimization allocates coding decisions under a rate constraint \citep{shoham1988bitalloc,ortega1998rd,sullivan1998rdo}. Value-of-information and adaptive acquisition methods similarly select observations by their expected benefit \citep{weiss2013voi,ma2019eddi,covert2023dfs}. We learn the reconstruction value of heterogeneous source representations for a fixed receiver system, guiding allocation without online receiver inference. Appendix~\ref{app:related} discusses the broader literature.

\section{Method}
\subsection{Receiver-conditional representation selection}
\label{sec:problem}
Let $X=(x_t)_{t=0}^{T-1}$ be a source video with frames in $\mathbb{R}^{H\times W\times3}$. Divide it into reconstruction intervals $X_i=(x_{iL},\ldots,x_{iL+L})$, $i=0,\ldots,N-1$, where $L$ is the temporal sampling factor, $N=\lfloor(T-1)/L\rfloor$, and neighbouring intervals share one boundary frame. The boundary frames are downsampled by a spatial factor $s$ to form the pixel anchors. The goal is to reconstruct the source at its original spatial and temporal resolution.

An \emph{action} $a=(q,f)\in\mathcal A$ pairs anchor quality $q$ with a \emph{metadata configuration} $f$, specifying representation families (e.g., skeleton, pose or edges), temporal sampling and fidelity; $f=\varnothing$ sends anchors only. Let $\hat Y_i^q$ denote decoded anchors and $\tilde M_i^{q,f}$ the completed metadata, which may depend on them. In the \emph{fixed receiver system}, $G_f$ denotes the frozen receiver configuration assigned to the families in $f$ before valuation, yielding $\hat X_i^a=G_f(\hat Y_i^q,\tilde M_i^{q,f})$. For a higher-is-better quality measure $\Qk$, define action value relative to a common reference $a_0$ as
\begin{equation}
V_i(a)=\Qk(X_i,\hat X_i^a)-\Qk(X_i,\hat X_i^{a_0}).
\label{eq:value}
\end{equation}
Quality is measured on the frames assigned to interval $i$. Anchors and metadata contribute to the same objective; the common reference leaves its rate-constrained maximizers unchanged.

An \emph{allocation} $\mathbf a\in\mathcal A^N$ is a sequence of actions. Shared boundaries couple their costs: $\Rk(\mathbf a)=\sum_{i=0}^{N-1}r_i(a_{i-1},a_i)$, where $a_{-1}$ is a start state and each transition charges newly transmitted anchors, metadata and signalling. Given budget $B$, the exact optimum within this menu and sequence rate model is
\begin{equation}
\mathbf a^*(B)\in\arg\max_{\mathbf a\in\mathcal A^N}
\sum_{i=0}^{N-1}V_i(a_i)
\quad\text{subject to}\quad
\Rk(\mathbf a)\leq B.
\label{eq:alloc}
\end{equation}
Codec constraints, such as a common anchor quality within a predictive stream, restrict the feasible action sequences. Equation~\ref{eq:alloc} depends on coding through its costs and on reconstruction through its values, providing a common interface for different codecs. Stream sizes and metadata amortization are specified in Appendix~\ref{app:billing}.

\subsection{Metadata and the reconstruction interface}
\label{sec:receiver}
\label{sec:coding}
\begin{figure}[b]
\centering
\includegraphics[width=\textwidth]{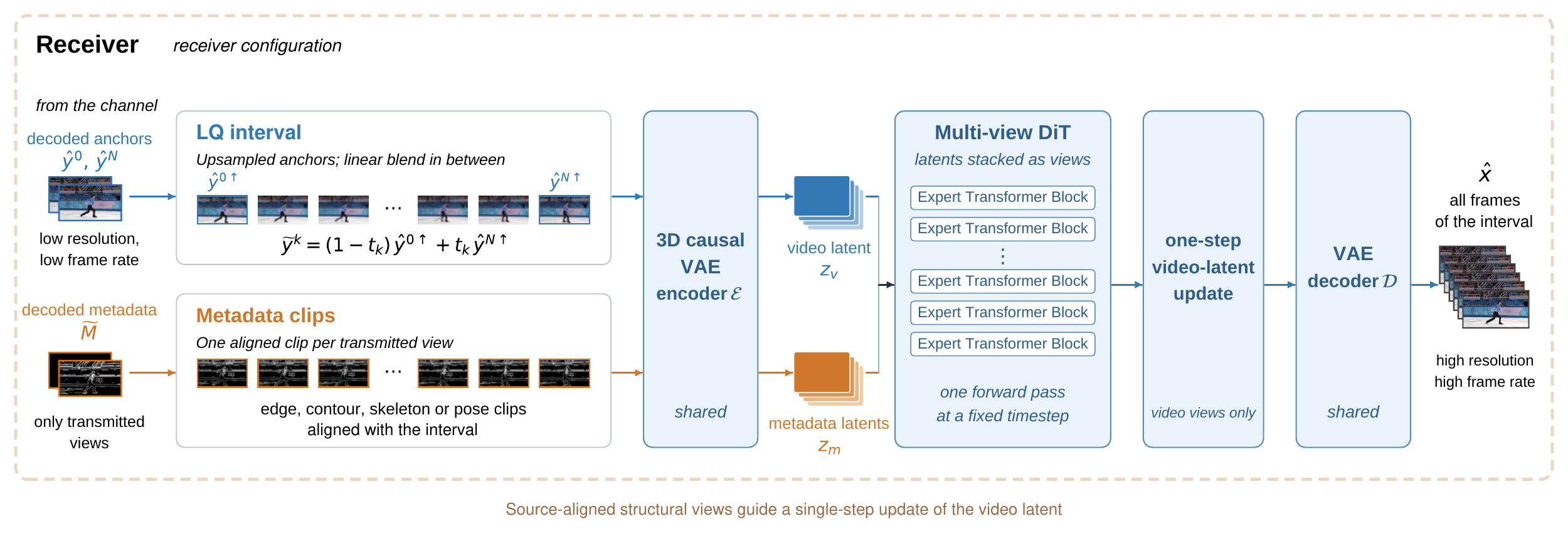}
\caption{Receiver configuration in the fixed receiver system. A shared variational autoencoder (VAE) encodes the initial video estimate and metadata as separate latent views. Joint attention conditions a one-step video update on transmitted evidence. Details are in Appendix~\ref{app:receiver}.}
\label{fig:receiver}
\end{figure}
Metadata is extracted from the source before degradation and coded into a separate stream; we refer to this setting as \emph{source-assisted transmission}. Geometric representations such as skeletons and body pose transmit compact parameters that are rendered at the receiver. Image-like representations such as edges and contours transmit coded curves, optionally at selected times, and the receiver completes the missing maps before reconstruction. Thus, representation family, temporal sampling and fidelity are explicit allocation decisions. Section~\ref{sec:setup} defines the experimental configurations; extraction and coding details are in Appendix~\ref{app:coding}.

The receiver configurations $G_f$ use a one-step video diffusion architecture (Figure~\ref{fig:receiver}) based on DOVE and CogVideoX \citep{chen2025dove,yang2024cogvideox}. Bilinear spatial upsampling and linear temporal blending of the decoded anchors form an initial video estimate. A shared VAE encodes this estimate and metadata renderings as separate latent views; joint attention updates the video latent in one step before decoding. The fixed system contains two preassigned frozen checkpoints: one for skeleton/pose views (also used for anchors-only actions) and one for edge/contour views. This mapping and all receiver parameters remain unchanged throughout valuation and allocation. Appendix~\ref{app:receiver} specifies the training protocol.

\subsection{Learning the receiver's information demand}
\label{sec:mvp}
Computing $V_i(a)$ for every action requires repeated receiver inference. We perform these evaluations offline and train \mvp{} to predict values from source and encoder statistics. Its inputs $s_i(a)$ summarize coding cost, anchor fidelity, payload structure and source motion. A pooled representation $\bar h_i$ of the candidate set supplies context about the alternatives available for that source interval. With $\pi(a)$ the mean value of action $a$ on the training set, \mvp{} learns a content-dependent residual:
\begin{equation}
\hat V_i(a)=\pi(a)+g_\theta(s_i(a),\bar h_i)
-g_\theta(s_i(a_0),\bar h_i).
\label{eq:mvp}
\end{equation}
Since $\pi(a_0)=0$, this construction preserves $\hat V_i(a_0)=0$. The prior captures stable differences among actions; the nonlinear residual learns when source content changes their usefulness.

The training objective combines value regression with the ranking needed for allocation. For a rate--value slope $\lambda$, define distributions over actions by
\begin{equation}
p_{i,\lambda}=\operatorname{softmax}\!\left((\mathbf V_i-\lambda\mathbf c_i)/\tau\right),
\qquad
\hat p_{i,\lambda}=\operatorname{softmax}\!\left((\hat{\mathbf V}_i-\lambda\mathbf c_i)/\tau\right),
\label{eq:choice}
\end{equation}
where $\mathbf c_i$ contains the local action costs used to form the training frontiers and $\tau>0$ is a temperature. These local scores provide a training surrogate; sequence allocation retains the transition costs in~\eqref{eq:alloc}. The loss is
\begin{equation}
\mathcal L(\theta)=
\mathbb E_{i,a}\!\left[\ell_\delta(\hat V_i(a)-V_i(a))\right]
+\lambda_{\mathrm{dec}}\mathbb E_{i,\lambda}\!\left[-\sum_{a\in\mathcal A}p_{i,\lambda}(a)\log\hat p_{i,\lambda}(a)\right],
\label{eq:loss}
\end{equation}
with Huber loss $\ell_\delta$ \citep{huber1964robust} and slopes sampled from training frontiers. The second term encourages agreement about useful actions at different budgets \citep{cao2007listnet}; model selection likewise uses allocation regret rather than value error. Model dimensions, features and all training choices are in Appendix~\ref{app:mvp}.

\subsection{Allocation without sender-side reconstruction}
\label{sec:alloc}
At deployment, predicted values replace measured values in~\eqref{eq:alloc}. For a multiplier $\lambda\geq0$, a chain dynamic program solves
\begin{equation}
\max_{\mathbf a}\ \sum_i\left[\hat V_i(a_i)-\lambda r_i(a_{i-1},a_i)\right].
\label{eq:lagrangian}
\end{equation}
Sweeping $\lambda$ yields candidate allocations, whose billed rates are checked against the budget without sender-side reconstruction. For evaluation, the \emph{menu-constrained oracle} is the exact measured-value optimum within the fixed candidate action space and stated sequence rate model, computed by a budget-indexed dynamic program. All uses of \emph{oracle} refer to this constrained optimum. The finite Lagrangian sweep need not attain every frontier point; all predictor arms use the same solver.

Value accuracy translates directly into allocation quality. If $|\hat V_i(a)-V_i(a)|\leq\epsilon_i$ for every feasible action and a feasible allocation $\hat{\mathbf a}$ is within $\eta$ of the maximum predicted total value under $B$, then
\begin{equation}
\sum_i V_i(a_i^*)-\sum_i V_i(\hat a_i)
\leq 2\sum_i\epsilon_i+\eta.
\label{eq:regret_bound}
\end{equation}
Prediction and optimization errors enter additively; Appendix~\ref{app:allocation} gives the proof and dynamic-programming recurrences.

\section{Experiments}
\label{sec:experiments}
\subsection{Experimental setup}
\label{sec:setup}
\label{sec:dataset}
\begin{figure}[t]
\centering
\includegraphics[width=\textwidth]{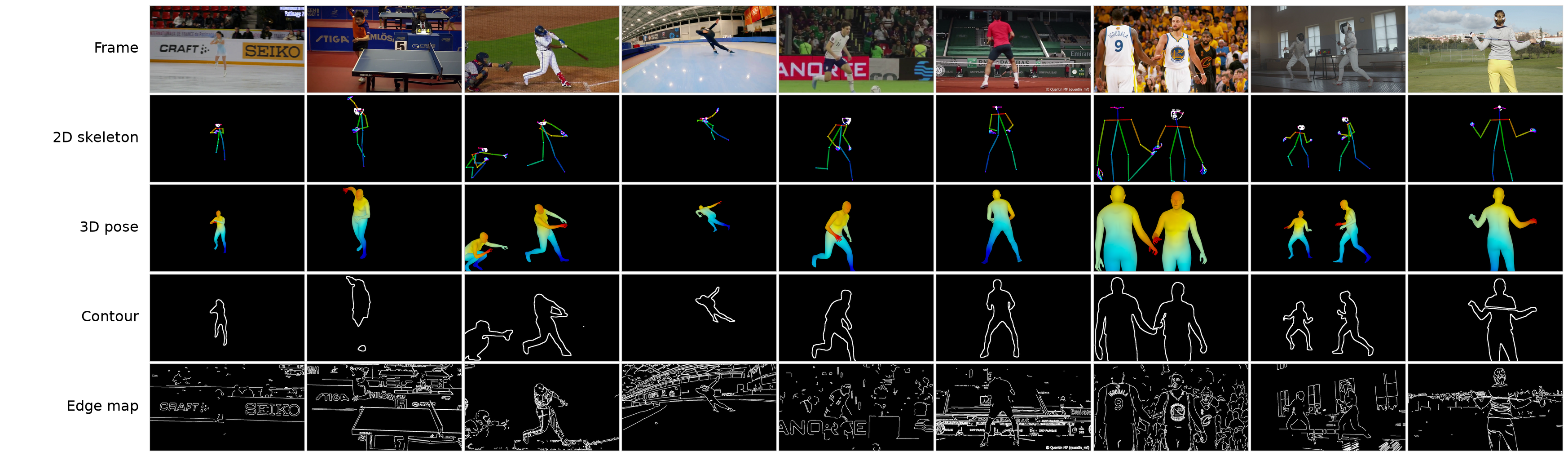}
\caption{\hcmeta{} source frames and aligned 2D skeletons, 3D poses, human contours and Canny edges. The representations expose different evidence about the same scene for studying what to transmit.}
\label{fig:dataset}
\end{figure}
\textbf{Data, task and metrics.} \hcmeta{} contains 50 held-out human-centric clips with aligned structural metadata (Figure~\ref{fig:dataset}); for general-video tests on GoPro and Adobe240 \citep{nah2017gopro,su2017adobe}, we extract edge metadata from the source frames. Following BF-STVSR \citep{kim2025bfstvsr}, $s=4$ and $L=8$: $1280\times720$ frames are reconstructed from $320\times180$ anchors eight frames apart. We report PSNR and SSIM on luma. \emph{Average} pools interval positions 0--7, while \emph{Center} averages positions 0 and 4 for methods that do not reconstruct every intermediate frame. Value learning uses Average PSNR as $\Qk$. Dataset, split and metric details are in Appendices~\ref{app:dataset}, \ref{app:receiver} and~\ref{app:baselines}.

\textbf{Metadata and action configurations.} Edge density is the retained fraction of skeletonized Canny pixels; 100\% denotes the full edge map. For temporally sparse edges, $k$ counts transmitted interior maps: $k=1$ sends position 4, and $k=3$ sends positions 2, 4 and 6. Boundary maps at positions 0 and 8 come from decoded anchors at zero metadata rate, and TPS-Inbetween \citep{zhu2025tps} completes the missing times. The primary unpruned $5\times5$ grid crosses five anchor QPs with anchors only, skeleton, skeleton plus 3D pose, 75\%-density sparse edges ($k=3$), and dense edges at all nine positions. The value reference $a_0$ is anchors only at QP 37. Fixed-budget edge comparisons use full-density maps with $k\in\{1,3\}$.

\textbf{Baselines, budgets and menus.} We compare joint STVSR models with video-frame-interpolation (VFI)--video-super-resolution (VSR) pipelines using the same decoded anchors; $\mathcal L_{\mathrm{RAFT}}$ denotes RAFT flow supervision during training. Lower codec QP gives higher anchor quality and rate. The reference budget $B_0$ is each clip's lossless anchor stream; \metast{} chooses the finest anchor QP for which anchors, metadata and signalling fit $B_0$. Rate--distortion experiments use H.264 and H.266 anchors, and direct compression codes the full-resolution source. Primary allocation and value learning use the complete 25-action grid. Codec curves use a benchmark-derived 12-action subset whose oracle is within 0.05\,dB of the full-grid oracle; it is not used for the primary predictor result. GoPro/Adobe240 use edge-based menus because pose metadata is unavailable. Rates are decimal KB per interval. Codec settings and all menu entries are in Appendix~\ref{app:billing}.

\textbf{Prediction and stream validation.} Grouped five-fold cross-validation fits all components within training folds. Table~\ref{tab:mvp} compares the item prior, rates-only ridge, ridge on \mvp{} inputs and a permutation control. Regret is the oracle PSNR minus the PSNR of the selected allocation; gain recovered is normalized from the best uniform action to the oracle. Group-stratified paired bootstrap gives confidence intervals. Actual mixed-QP streams at ten budgets validate rate billing; Appendices~\ref{app:mvp} and~\ref{app:mixed_stream} give details.

\subsection{Structural evidence improves reconstruction quality}
\label{sec:main}
\begin{table}[t]
\centering
\caption{End-to-end transmission-system comparison at the lossless-anchor reference budget $B_0$ (PSNR\,/\,SSIM on Y; $\times4$ space, $\times8$ time). \metast{} uses re-coded anchors and the full-density, three-map edge configuration ($k=3$). Bold marks the best score per column and metric.}
\label{tab:main}
\label{tab:main_full}
\small
\setlength{\tabcolsep}{2.5pt}
\renewcommand{\arraystretch}{1.1}
\resizebox{\textwidth}{!}{%
\begin{tabular}{ll|cc|cc|cc}
\toprule
\multicolumn{2}{c|}{Method} & \multicolumn{2}{c|}{\hcmeta{}} & \multicolumn{2}{c|}{GoPro} & \multicolumn{2}{c}{Adobe240} \\
VFI & VSR & \textit{Center} & \textit{Average} & \textit{Center} & \textit{Average} & \textit{Center} & \textit{Average} \\
\midrule
\multirow{4}{*}{Super SloMo} & Bicubic & 29.12 / 0.8421 & 27.13 / 0.8142 & 27.04 / 0.7937 & 26.06 / 0.7720 & 26.09 / 0.7435 & 25.29 / 0.7279 \\
 & EDVR & 30.37 / 0.8616 & 27.45 / 0.8242 & 28.24 / 0.8322 & 26.30 / 0.7960 & 27.25 / 0.7972 & 25.95 / 0.7682 \\
 & BasicVSR & 30.14 / 0.8542 & 27.33 / 0.8201 & 28.23 / 0.8308 & 26.36 / 0.7977 & 27.28 / 0.7961 & 25.94 / 0.7679 \\
 & DOVE & 28.56 / 0.8513 & 26.46 / 0.8183 & 26.87 / 0.8000 & 25.05 / 0.7560 & 26.27 / 0.7764 & 24.76 / 0.7358 \\
\midrule
\multirow{4}{*}{AMT-S} & Bicubic & 29.53 / 0.8490 & 28.14 / 0.8341 & 27.90 / 0.8092 & 27.28 / 0.7942 & 26.79 / 0.7624 & 26.24 / 0.7473 \\
 & EDVR & 30.76 / 0.8717 & 28.75 / 0.8526 & 29.11 / 0.8436 & 28.12 / 0.8250 & 28.10 / 0.8114 & 27.19 / 0.7909 \\
 & BasicVSR & 30.78 / 0.8714 & 28.78 / 0.8534 & 29.09 / 0.8416 & 28.11 / 0.8245 & 28.14 / 0.8113 & 27.26 / 0.7933 \\
 & DOVE & 29.40 / 0.8716 & 28.15 / 0.8590 & 28.08 / 0.8309 & 27.67 / 0.8232 & 27.46 / 0.8112 & 27.17 / 0.8058 \\
\midrule
\multirow{4}{*}{DAIN} & Bicubic & 29.33 / 0.8481 & 27.77 / 0.8323 & 26.92 / 0.7911 & 26.11 / 0.7740 & 26.01 / 0.7461 & 25.40 / 0.7321 \\
 & EDVR & 30.19 / 0.8643 & 27.86 / 0.8420 & 28.01 / 0.8239 & 26.37 / 0.7964 & 27.06 / 0.7895 & 26.01 / 0.7703 \\
 & BasicVSR & 30.27 / 0.8647 & 27.90 / 0.8429 & 28.00 / 0.8227 & 26.46 / 0.7966 & 27.07 / 0.7890 & 26.23 / 0.7725 \\
 & DOVE & 28.61 / 0.8475 & 27.08 / 0.8307 & 26.63 / 0.7915 & 25.35 / 0.7654 & 26.09 / 0.7712 & 25.14 / 0.7505 \\
\midrule
\multicolumn{2}{c|}{Zooming SlowMo} & 32.13 / 0.9037 & -- / -- & 30.69 / 0.8847 & -- / -- & 30.26 / 0.8821 & -- / -- \\
\multicolumn{2}{c|}{TMNet} & 31.76 / 0.8963 & 29.36 / 0.8792 & 30.14 / 0.8692 & 28.83 / 0.8514 & 29.41 / 0.8524 & 28.30 / 0.8354 \\
\midrule
\multicolumn{2}{c|}{VideoINR} & 30.94 / 0.8935 & 29.10 / 0.8797 & 30.26 / 0.8792 & 29.41 / 0.8669 & 29.92 / 0.8746 & 29.27 / 0.8651 \\
\multicolumn{2}{c|}{MoTIF} & 31.57 / 0.8967 & 29.44 / 0.8823 & 31.04 / 0.8877 & 30.04 / 0.8773 & 30.63 / 0.8839 & 29.82 / 0.8750 \\
\midrule
\multicolumn{2}{c|}{BF-STVSR + $\mathcal{L}_{\mathrm{RAFT}}$} & 31.66 / 0.8989 & 29.63 / 0.8859 & 31.14 / 0.8893 & 30.20 / 0.8799 & 30.84 / 0.8877 & 30.14 / \textbf{0.8808} \\
\multicolumn{2}{c|}{BF-STVSR} & 31.63 / 0.8979 & 29.56 / 0.8845 & 31.17 / 0.8898 & 30.22 / 0.8802 & 30.83 / \textbf{0.8880} & 30.12 / \textbf{0.8808} \\
\midrule
\multicolumn{2}{c|}{\textbf{\metast{}} (edge map, $k{=}3$)} & \textbf{33.84} / \textbf{0.9061} & \textbf{32.65} / \textbf{0.8997} & \textbf{32.75} / \textbf{0.9129} & \textbf{32.34} / \textbf{0.9102} & \textbf{31.19} / 0.8749 & \textbf{30.73} / 0.8715 \\
\bottomrule
\end{tabular}}
\end{table}

At the matched budget $B_0$, reallocating anchor bytes to structure raises \hcmeta{} Average PSNR from 29.63 to 32.65\,dB, a 3.0\,dB \rev{system} gain over the strongest pixel-only baseline (Table~\ref{tab:main}). This comparison isolates the source-assisted interface; Sections~\ref{sec:allocation} and~\ref{sec:learned} isolate adaptive selection and value prediction. \rev{Appendix~\ref{app:rev_gains} separates the three gains.} Transmitted edges preserve limbs, silhouettes and printed detail that pixel-only methods blur or duplicate (Figure~\ref{fig:qual}); additional qualitative results are provided in Appendix~\ref{app:additional_qualitative}.

\begin{figure}[t]
\centering
\begin{subfigure}[t]{0.49\textwidth}
\includegraphics[width=\textwidth]{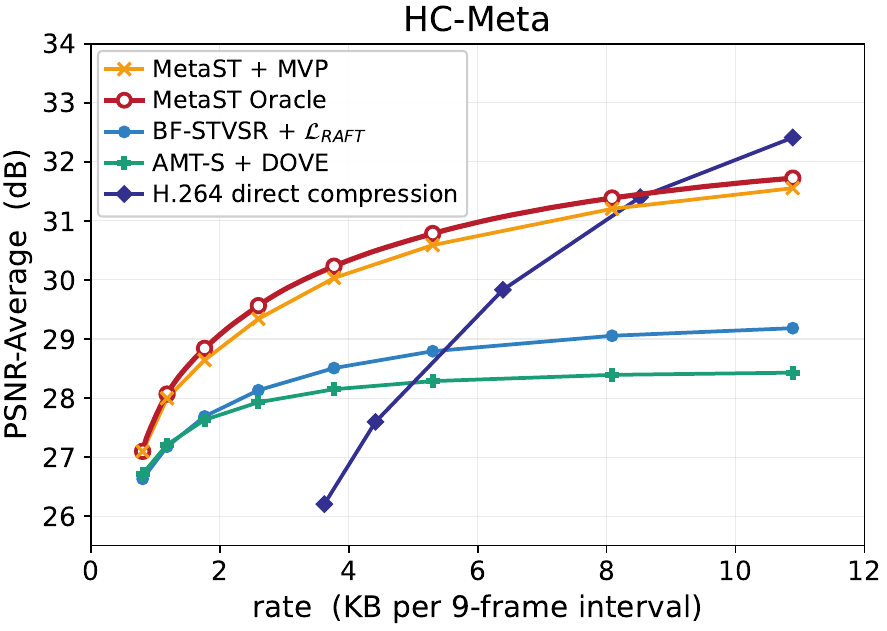}
\caption{H.264 anchors.}\label{fig:rd264}
\end{subfigure}\hfill
\begin{subfigure}[t]{0.49\textwidth}
\includegraphics[width=\textwidth]{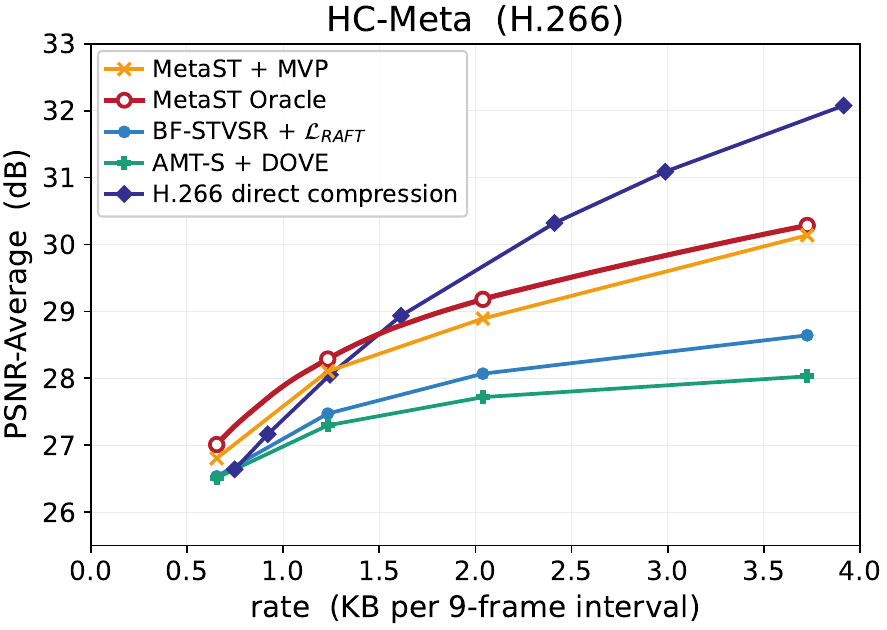}
\caption{H.266 anchors.}\label{fig:rd266}
\end{subfigure}
\caption{\hcmeta{} codec curves. \metast{} Oracle is the exact measured-value optimum within the fixed 12-action menu and stated sequence rate model. Primary learned allocation uses the unpruned 25-action grid (Table~\ref{tab:mvp}). Rates include anchors, metadata and signalling for \metast{}, anchors for pixel-only STVSR, and the source stream for direct compression.}
\label{fig:rd}
\end{figure}

On the H.264 curves, cleaner anchors eventually reach a pixel-only reconstruction ceiling because they do not resolve unobserved motion (Figure~\ref{fig:rd264}). Oracle metadata allocation remains 1.2--2.9\,dB above BF-STVSR over 1.8--17.7\,KB; at 5.3\,KB, the scores are 30.79 versus 28.79\,dB. Targeted structure is also competitive with direct full-resolution H.264 below the 8.7\,KB crossover.

\subsection{Content and budget determine the useful representation}
\label{sec:allocation}
\begin{figure}[t]
\centering
\includegraphics[width=0.95\textwidth]{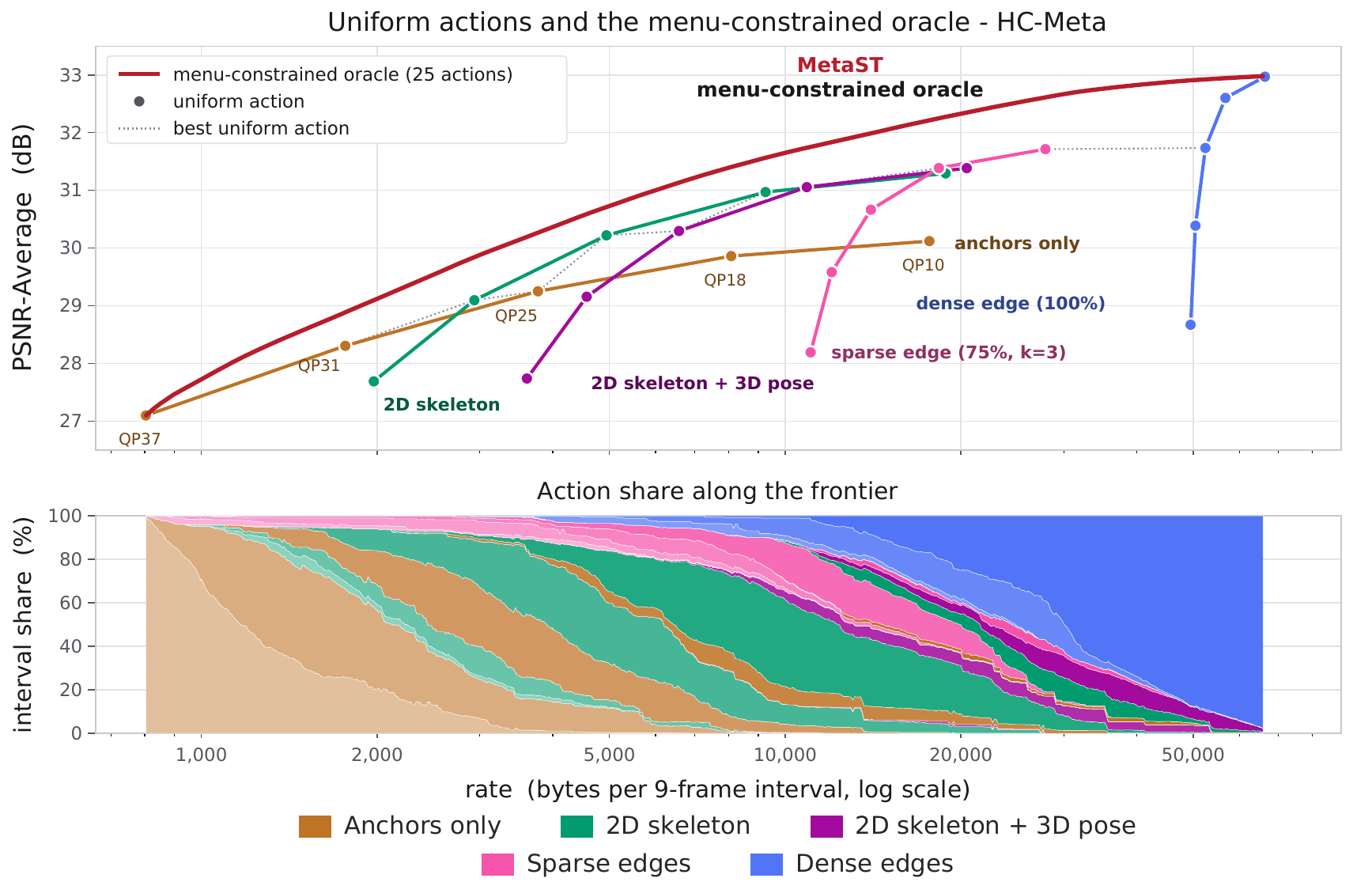}
\caption{Adaptive allocation on the unpruned 25-action grid. Top: uniform actions, their envelope and the exact oracle. Bottom: action shares; colours denote metadata and shades denote anchor QP. Figure~\ref{fig:alloc_full} gives the full legend.}
\label{fig:alloc}
\end{figure}

Figure~\ref{fig:alloc} isolates adaptive selection by comparing the oracle with uniform actions. At the rates of the QP-25 sparse-edge, dense-edge and anchors-only actions, allocation gains 1.32, 1.19 and 1.02\,dB, respectively. The frontier uses 22 of 25 actions, including mixtures at a single budget.

The allocation progresses from anchors and compact skeletons at low rates to sparse and then dense edges as the budget grows. Selective transmission avoids paying for detailed maps where compact metadata suffices; at the highest rates, uniform dense edges nearly reach the oracle. Thus, useful evidence depends jointly on content, anchor quality and budget, and the decision structure is learned by the Metadata Value Predictor.

\begin{table}[t]
\centering
\caption{Metadata ablation at $B_0$ (PSNR\,/\,SSIM). Edge rows use full-density maps; $k$ counts transmitted interior maps and missing times are interpolated. Anchor QP adapts to the budget; pose is evaluated on \hcmeta{}. Bold marks the best score per column and metric.}
\label{tab:ablation}
\label{tab:ablation_full}
\small
\setlength{\tabcolsep}{2.5pt}
\renewcommand{\arraystretch}{1.1}
\resizebox{\textwidth}{!}{%
\begin{tabular}{l|cc|cc|cc}
\toprule
 & \multicolumn{2}{c|}{\hcmeta{}} & \multicolumn{2}{c|}{GoPro} & \multicolumn{2}{c}{Adobe240} \\
Configuration & \textit{Center} & \textit{Average} & \textit{Center} & \textit{Average} & \textit{Center} & \textit{Average} \\
\midrule
Edges, $k=1$ & 32.78 / 0.9027 & 30.59 / 0.8856 & 30.50 / 0.8836 & 29.24 / 0.8636 & 29.14 / 0.8512 & 28.02 / 0.8326 \\
Edges, $k=3$ & \textbf{33.84} / 0.9061 & \textbf{32.65} / 0.8997 & \textbf{32.75} / \textbf{0.9129} & \textbf{32.34} / \textbf{0.9102} & \textbf{31.19} / \textbf{0.8749} & \textbf{30.73} / \textbf{0.8715} \\
\midrule
2D skeleton & 32.96 / 0.9070 & 31.60 / 0.8993 & -- & -- & -- & -- \\
3D pose & 32.71 / 0.9048 & 31.25 / 0.8964 & -- & -- & -- & -- \\
2D skeleton + 3D pose & 33.01 / \textbf{0.9074} & 31.68 / \textbf{0.8999} & -- & -- & -- & -- \\
\bottomrule
\end{tabular}}
\end{table}

At $B_0$, compact skeletons provide substantial gains, while full-density $k=3$ edges achieve the highest PSNR on all three datasets (Table~\ref{tab:ablation}). Adding body pose to skeletons helps little here, motivating receiver-value prediction rather than a fixed ranking by semantic richness.

\subsection{Learned values reduce allocation regret}
\label{sec:learned}
\begin{figure}[t]
\centering
\begin{subfigure}[t]{0.49\textwidth}
\includegraphics[width=\textwidth]{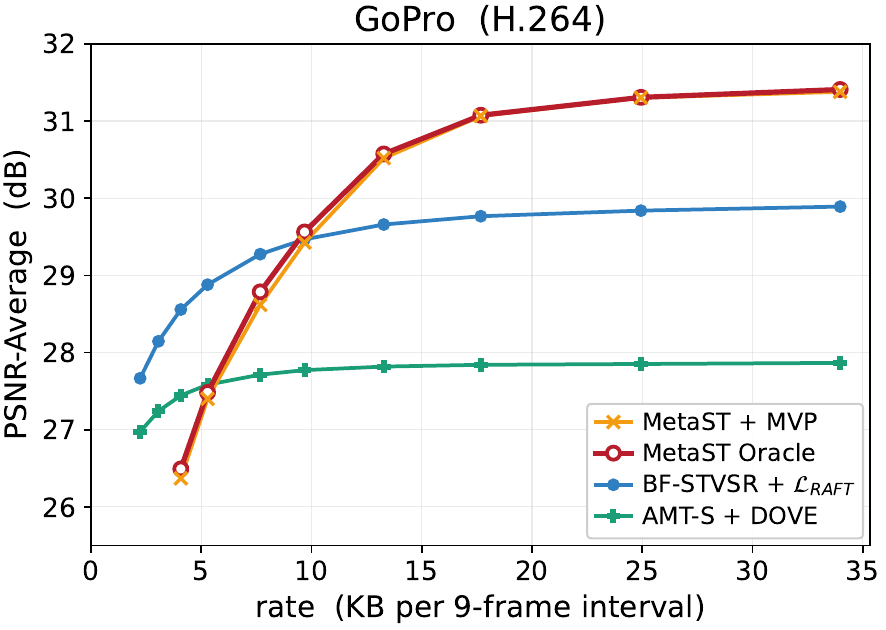}
\caption{GoPro.}\label{fig:gopro}
\end{subfigure}\hfill
\begin{subfigure}[t]{0.49\textwidth}
\includegraphics[width=\textwidth]{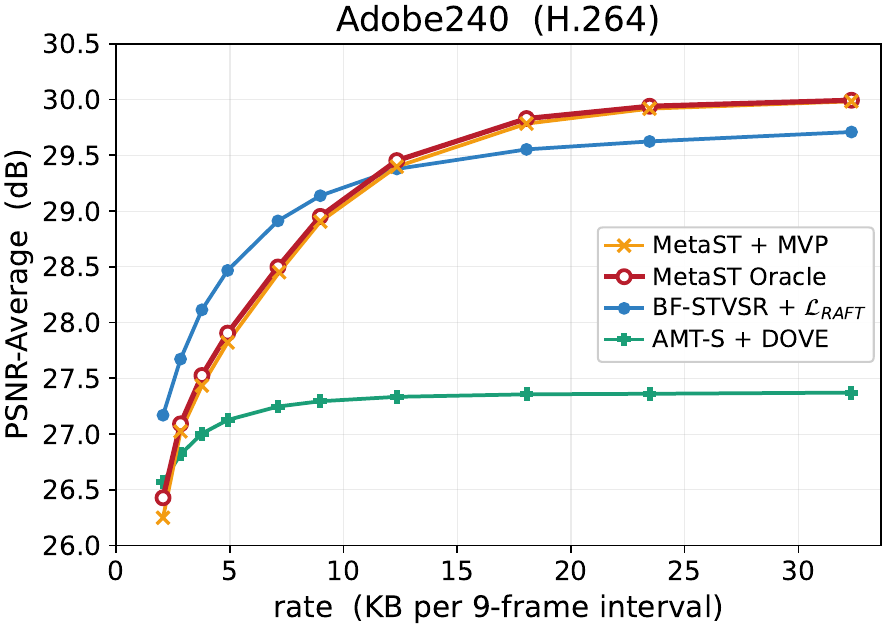}
\caption{Adobe240.}\label{fig:adobe}
\end{subfigure}
\caption{General-video H.264 curves, discussed in Section~\ref{sec:general}. \metast{} Oracle is the exact optimum within each fixed edge-based menu; rates include anchors, metadata and signalling. Appendix~\ref{app:general} specifies the menus.}
\label{fig:general_rd}
\end{figure}

On the unpruned 25-action grid, \mvp{} reduces mean regret from 0.220 to 0.148\,dB (33\%) and recovers 79.4\% of the oracle gain, versus 69.3\% for rates-only ridge and 65.0\% for the item prior (Table~\ref{tab:mvp}). The paired reduction is 0.072\,dB, with a 95\% interval of $[0.031,0.122]$ from a group-stratified paired bootstrap; all arms use identical allocation and rate accounting.

\begin{table}[t]
\centering
\normalsize
\captionsetup{font=normalsize,position=top,skip=\baselineskip}
\setlength{\parskip}{0pt}
\renewcommand{\arraystretch}{1}
\begin{minipage}[t]{0.575\textwidth}
\vspace{0pt}
\caption{25-action grid: mean and 90th-percentile (P90) regret (dB); gain is relative to the best uniform action.}
\label{tab:mvp}
\end{minipage}\hfill%
\begin{minipage}[t]{0.40\textwidth}
\vspace{0pt}
\caption{Mixed-QP H.264 validation: deviations from billing over ten budgets.}
\label{tab:stream_summary}
\end{minipage}
\par\nointerlineskip
\begin{minipage}[t]{0.575\textwidth}
\vspace{0pt}
\centering
\begin{tabular*}{\linewidth}{@{\extracolsep{\fill}}lrrr@{}}
\toprule
Value model & Mean & P90 & Gain \\
\midrule
Item prior & 0.252 & 0.441 & 65.0\% \\
Rates-only ridge & 0.220 & 0.412 & 69.3\% \\
Ridge on \mvp{} inputs & 0.230 & 0.342 & 68.1\% \\
\mvp{}, permuted & 0.349 & 0.489 & 51.4\% \\
\textbf{\mvp{}} & \textbf{0.148} & \textbf{0.216} & \textbf{79.4\%} \\
\bottomrule
\end{tabular*}
\end{minipage}\hfill%
\begin{minipage}[t]{0.40\textwidth}
\vspace{0pt}
\centering
\newlength{\streamrowskip}
\setlength{\streamrowskip}{\baselineskip}
\newcommand{\streamrowstrut}{\rule[-0.375\streamrowskip]{0pt}{1.25\streamrowskip}}
\begin{tabular*}{\linewidth}{@{\extracolsep{\fill}}lr@{}}
\toprule
Quantity & Deviation \\
\midrule
\streamrowstrut Anchor rate & $-0.5\%$ to $+2.3\%$ \\
\streamrowstrut Sequence rate & $-0.51\%$ to $+1.92\%$ \\
\streamrowstrut Average PSNR & $<0.07$\,dB (abs.) \\
\streamrowstrut Center PSNR & $<0.09$\,dB (abs.) \\
\bottomrule
\end{tabular*}
\end{minipage}
\end{table}

With identical descriptors, nonlinear \mvp{} improves mean regret from 0.230 to 0.148\,dB; permuting its predictions raises regret to 0.349\,dB. It also improves P90 regret (0.412 to 0.216\,dB) and action-value rank correlation (0.932 to 0.951) over rates-only ridge (Appendix~\ref{app:mvp}).

On the supplementary 12-action subset, improvement peaks at 2--10\,KB (0.337 to 0.186\,dB; 45\%). Above 30\,KB, rates-only ridge and \mvp{} approach the oracle (0.049 and 0.042\,dB), while maximum regret falls from 0.53 to 0.28\,dB (Appendix~\ref{app:mvp}).

\subsection{Coded-stream realization and codec dependence}
\label{sec:h266}
\label{sec:general}
\textbf{Realizing adaptive allocations.} Actual mixed-QP H.264 streams for 50 clips at 10 budgets change sequence rate by $-0.51$ to $+1.92\%$ and dataset Average PSNR by less than 0.07\,dB (Table~\ref{tab:stream_summary}). Cached sparse completion isolates predictive anchor coding; Appendix~\ref{app:mixed_stream} gives full results.

\textbf{Stronger anchor coding.} With one H.266 anchor QP per clip, oracle allocation remains above pixel-only STVSR across the plotted range (Figure~\ref{fig:rd266}): at 1.23\,KB it reaches 28.3 versus 27.47\,dB for BF-STVSR. Direct H.266 crosses over near 1.4\,KB, showing that codec efficiency determines the useful operating range.

\textbf{General video.} Source assistance improves Average PSNR at $B_0$ by 2.1\,dB on GoPro and 0.6\,dB on Adobe240 (Table~\ref{tab:main}). The oracle surpasses BF-STVSR above 10\,KB on GoPro and 11\,KB on Adobe240, gaining 1.5\,dB near 34\,KB on GoPro and 0.3\,dB at Adobe240's highest rate (Figure~\ref{fig:general_rd}).

\begin{figure}[t]
\centering
\includegraphics[width=\textwidth,trim=5.5 5.5 5.5 6.5,clip]{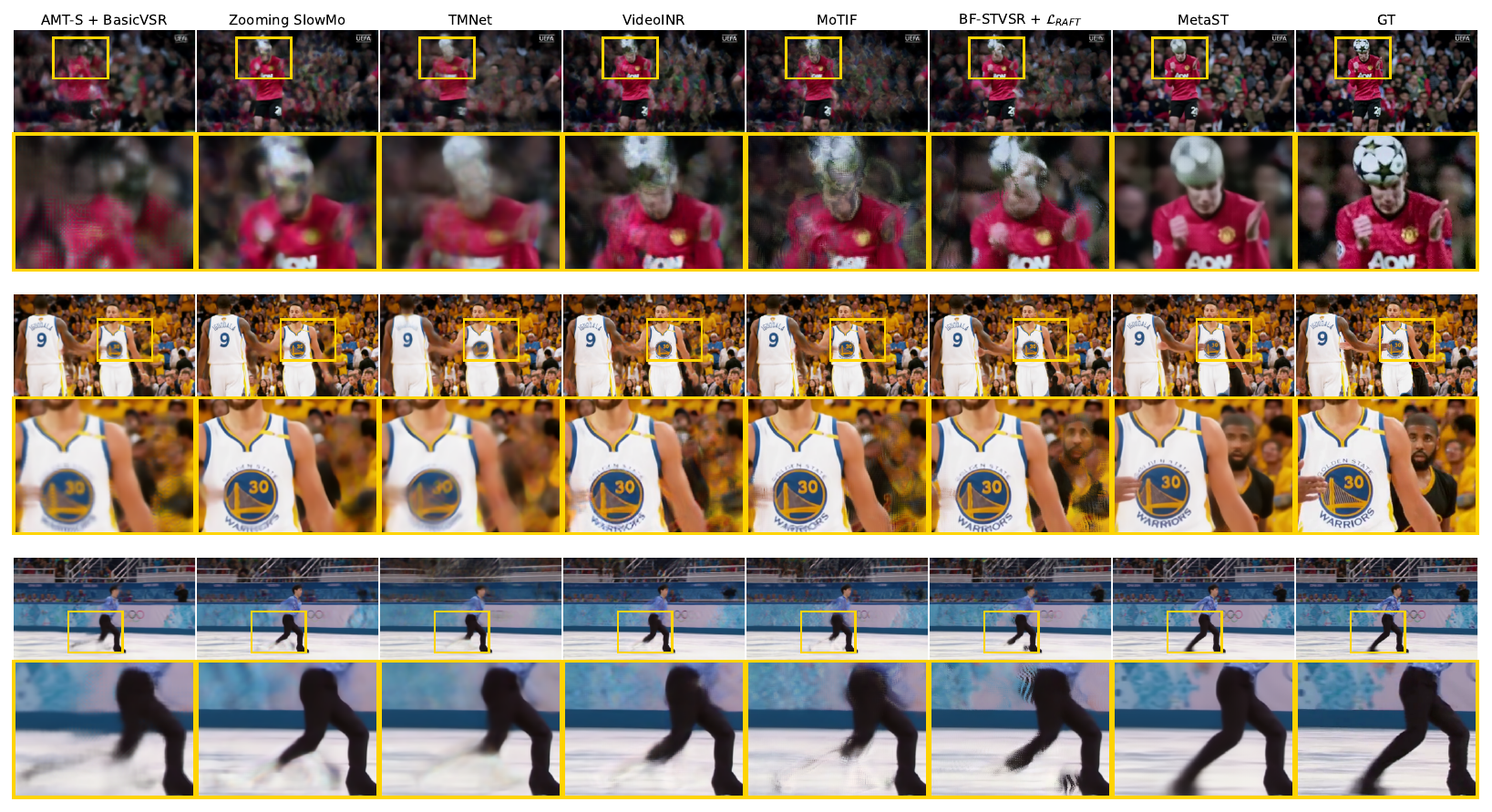}
\caption{\hcmeta{} reconstructions at $B_0$, with full frames and crops. Columns are labelled above. The full-density $k=3$ edge configuration preserves articulated motion and fine structure.}
\label{fig:qual}
\label{sec:qual}
\end{figure}

\begin{figure}[t]
\centering
\includegraphics[width=\textwidth,trim=5.5 5.5 5.5 6.5,clip]{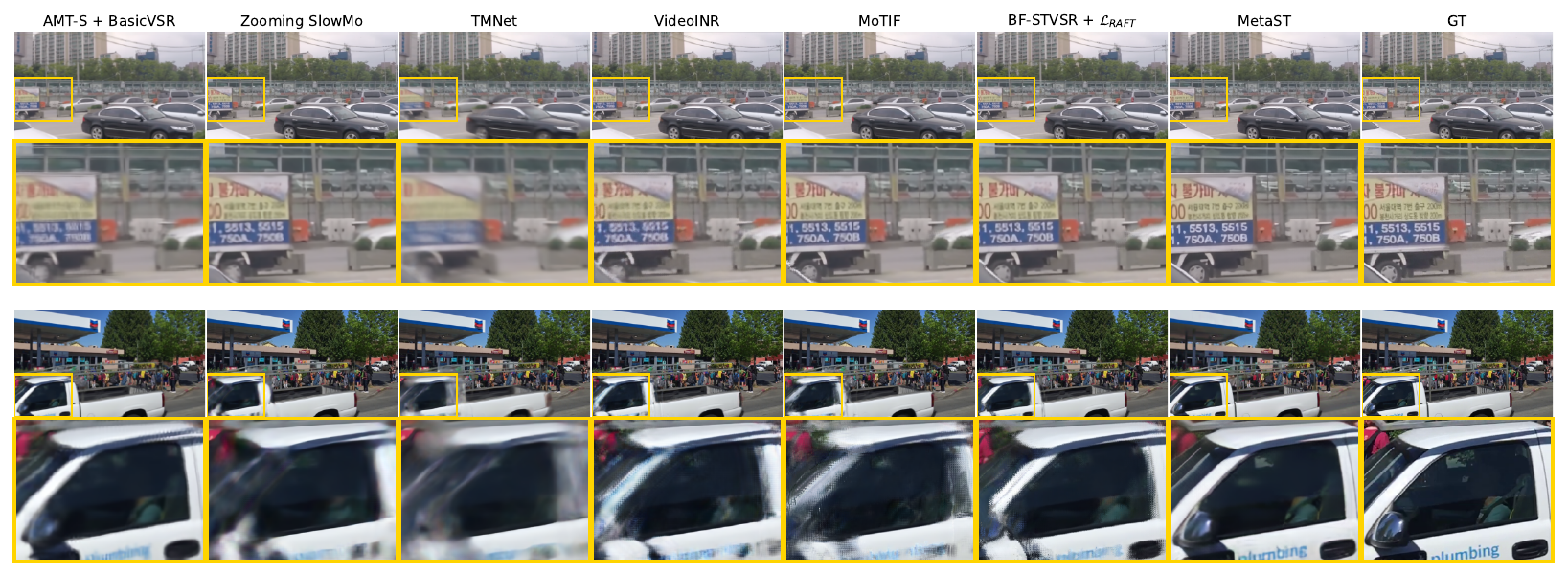}
\caption{GoPro (top) and Adobe240 (bottom) reconstructions at $B_0$ using adaptive $k=3$/dense edge actions. Columns follow Figure~\ref{fig:qual}; Appendix~\ref{app:billing} gives the codec configuration.}
\label{fig:qual_general}
\end{figure}

\section{Discussion and Limitations}
\label{sec:discussion}
Primary representation selection and value learning use the unpruned 25-action grid; the 12-action subset serves only codec curves and supplementary analyses. Gains with widely deployed H.264 \citep{fraunhoferAVC} and the narrower advantage over direct H.266 motivate stronger metadata coding. New codecs update costs and receiver values; extending value prediction to new representation families and video domains remains open.

\section{Conclusion}
\metast{} allocates transmission budgets by receiver-conditional reconstruction value. Source structure improves the system, while learned valuation reduces adaptive allocation regret. The broader principle is to preserve the source-specific evidence a generative receiver needs to resolve ambiguity, with representation choices shaped by content and budget.

\clearpage
\subsubsection*{Reproducibility statement}
Appendix~\ref{app:dataset} specifies the \hcmeta{} data and frame accounting. Appendices~\ref{app:coding}--\ref{app:receiver} describe metadata processing and receiver training; Appendices~\ref{app:billing} and~\ref{app:allocation} give coding, billing and allocation details; Appendix~\ref{app:mvp} gives predictor inputs, training and grouped validation. Appendix~\ref{app:baselines} specifies baseline models and metrics, and Appendix~\ref{app:tables} collects numerical results. Code, the \hcmeta{} evaluation lists and metadata streams will be released.

\subsubsection*{AI use statement}
We used generative AI tools to improve the readability of the manuscript, assist with modifications to scientific figures, and create or edit software code. The authors reviewed the AI-assisted text and figures and verified the relevant code before use. The authors take full responsibility for the final content of the paper, including its claims, figures, and code.

\bibliography{refs}
\bibliographystyle{iclr2027_conference}

\clearpage
\appendix
\section{Additional Qualitative Results on \hcmeta{}}
\label{app:additional_qualitative}

\begin{figure}[!ht]
\centering
\includegraphics[width=\textwidth]{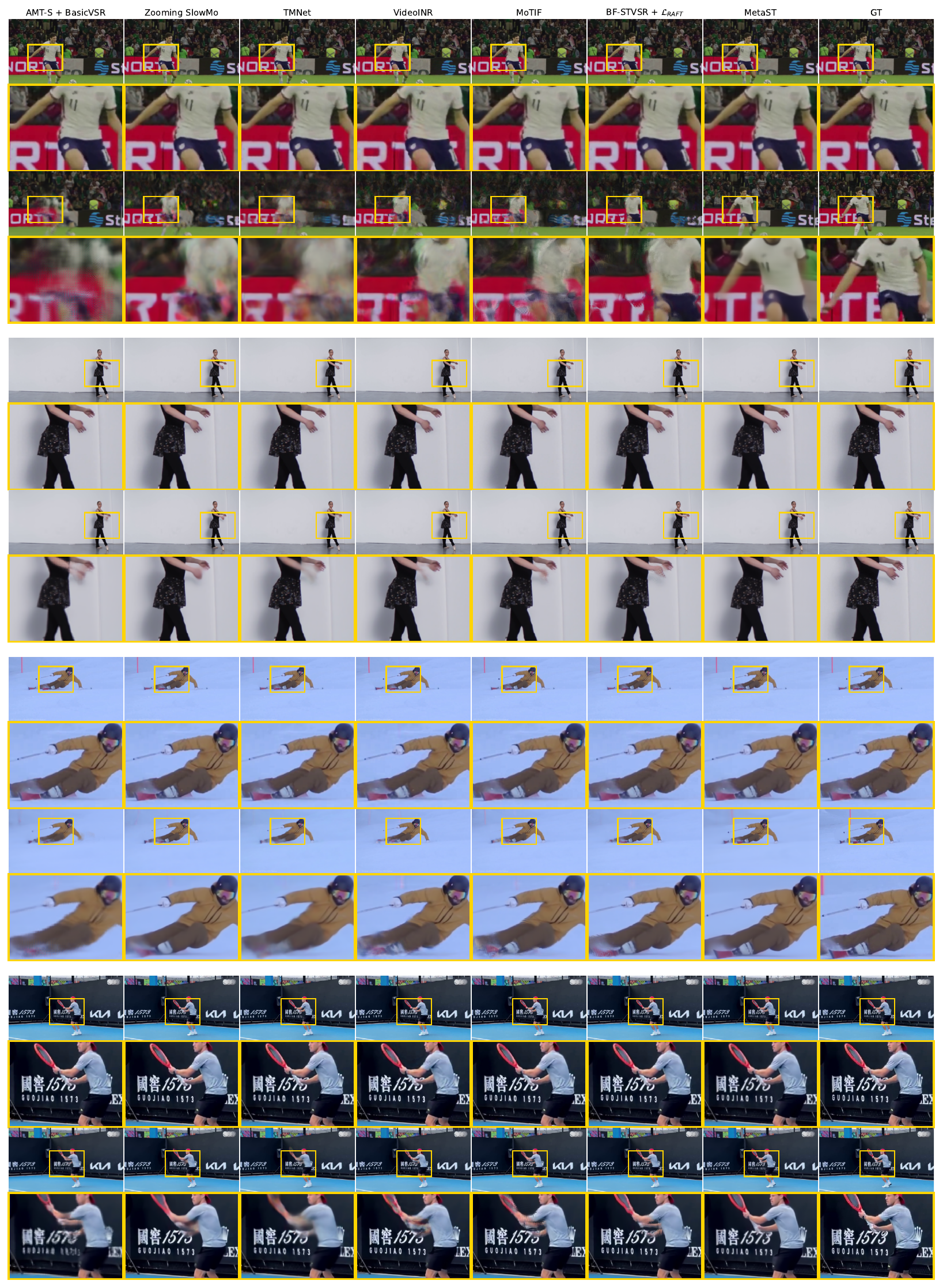}
\caption{Additional fixed-budget reconstructions on \hcmeta{} (I). For each window, from top to bottom: the transmitted anchor frame with the crop box, its crop, the centre frame with the same box, its crop. Columns as in Figure~\ref{fig:qual}; same bytes for every method.}
\label{fig:qual_hcmeta_a}
\end{figure}

\begin{figure}[p]
\centering
\includegraphics[width=\textwidth]{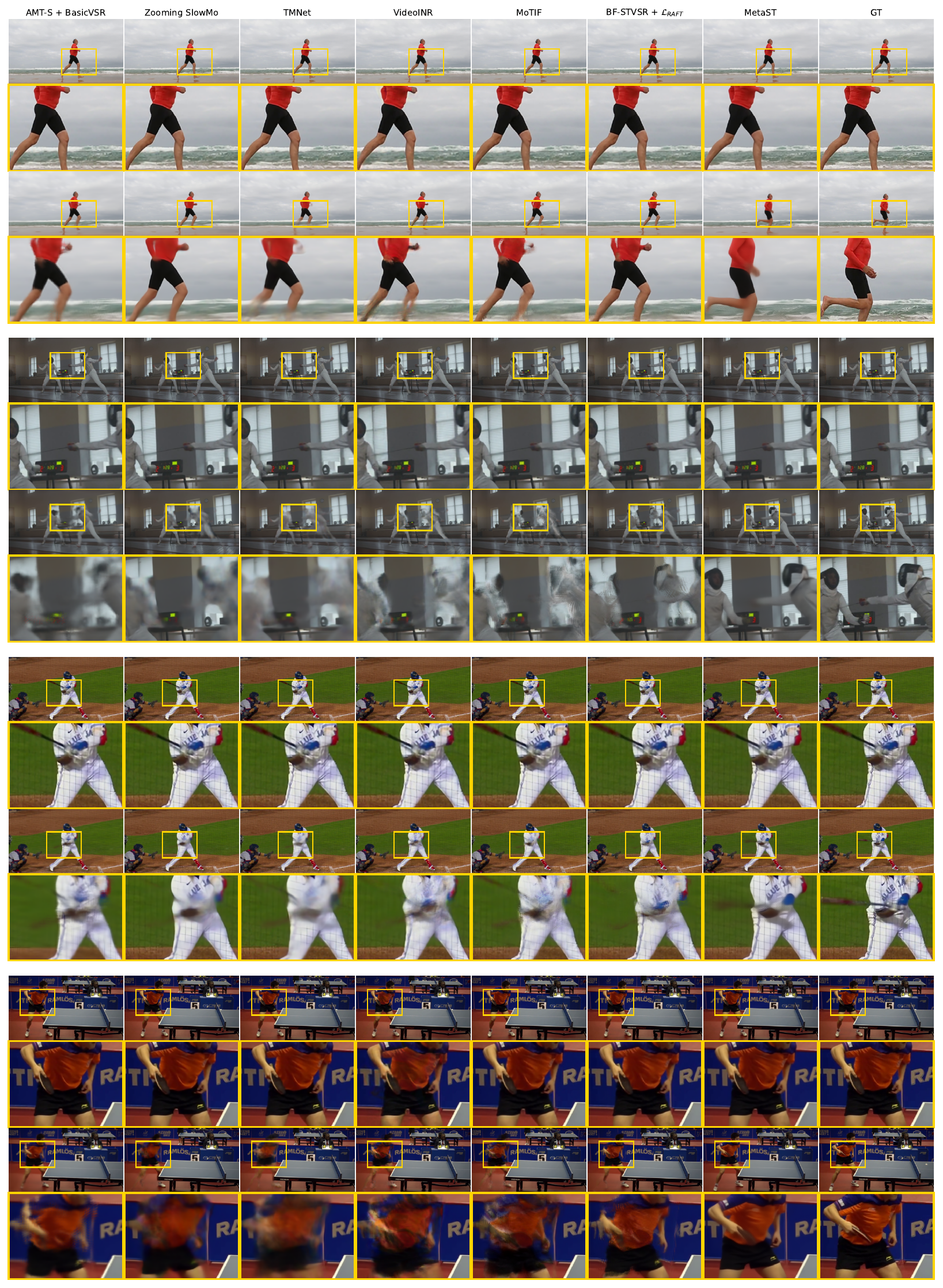}
\caption{Additional fixed-budget reconstructions on \hcmeta{} (II); layout and columns as in Figure~\ref{fig:qual_hcmeta_a}.}
\label{fig:qual_hcmeta_b}
\end{figure}
\clearpage

\section{\hcmeta{}: construction and evaluation splits}
\label{app:dataset}

\paragraph{Source corpus.} \hcmeta{} is the evaluation benchmark introduced here, built on the CHKI-Video source corpus \citep{guo2025chki}, a human-centric video corpus with per-frame 2D keypoints and SMPL-X body-model annotations whose clips originate from the SportsSloMo benchmark \citep{chen2024sportsslomo} and from Pexels. Receiver training and \hcmeta{} evaluation use disjoint CHKI-Video splits.

\paragraph{Evaluation set.} The \hcmeta{} evaluation set consists of 50 clips in two provenance subsets: 34 originating from SportsSloMo and 16 from Pexels, at $1280\times720$, evaluated with the stride-8 reconstruction protocol of GoPro/Adobe240 (interval $i$ covers frames $8i,\dots,8i{+}8$). Average scores use positions 0--7 of each complete interval; the last boundary frame and incomplete trailing intervals are excluded. The 7,448 source frames therefore yield 7,200 distinct scored frames. Table~\ref{tab:datastats} gives the statistics; clips are between 21 and 519 frames long.
\begin{table}[ht]
\centering\small
\caption{\hcmeta{} evaluation set.}
\label{tab:datastats}
\begin{tabular}{l|ccc}
\toprule
 & SportsSloMo & Pexels & All \\
\midrule
Clips & 34 & 16 & 50 \\
Frames & 1,816 & 5,632 & 7,448 \\
Reconstruction intervals (stride 8) & 207 & 693 & 900 \\
Average-scored frames & 1,656 & 5,544 & 7,200 \\
Cross-validation groups for \mvp{} & 16 & 16 & 32 \\
\bottomrule
\end{tabular}
\end{table}

\paragraph{Composition.} The SportsSloMo subset was drawn with a fixed random seed from the corpus's test clips and covers tennis, basketball, soccer, American football, baseball, table tennis, gymnastics, figure skating and skiing. The Pexels subset consists of free-to-use stock videos contributed by the Pexels creator community, which CHKI-Video retrieved with keywords for everyday and athletic human movement (walking, kicking, throwing, catching, climbing) in varied indoor and outdoor scenes; the 16 clips are the longest Pexels test clips of the corpus. Content duplicates were removed.

\paragraph{Representation families.} For every frame we assemble: a \emph{2D skeleton}, the whole-body keypoints of the annotation rendered as a coloured limb-and-joint image in DWPose style \citep{yang2023dwpose}; a \emph{3D pose}, the SMPL-X body surface \citep{loper2015smpl,pavlakos2019smplx} of the annotation rendered into the camera as a colour-coded surface map; a \emph{contour}, the boundary of the human segmentation masks distributed with the corpus, coded with the contour codec of Appendix~\ref{app:coding}; and a Canny \emph{edge map} \citep{canny1986} of the source frame (thresholds 50/100, $5\times5$ Gaussian smoothing with $\sigma=1.4$). Skeleton and 3D-pose renderings are indexed by frame position within the clip.

\section{Metadata coding and interpolation}
\label{app:coding}
\begin{figure}[t]
\centering
\includegraphics[width=\textwidth]{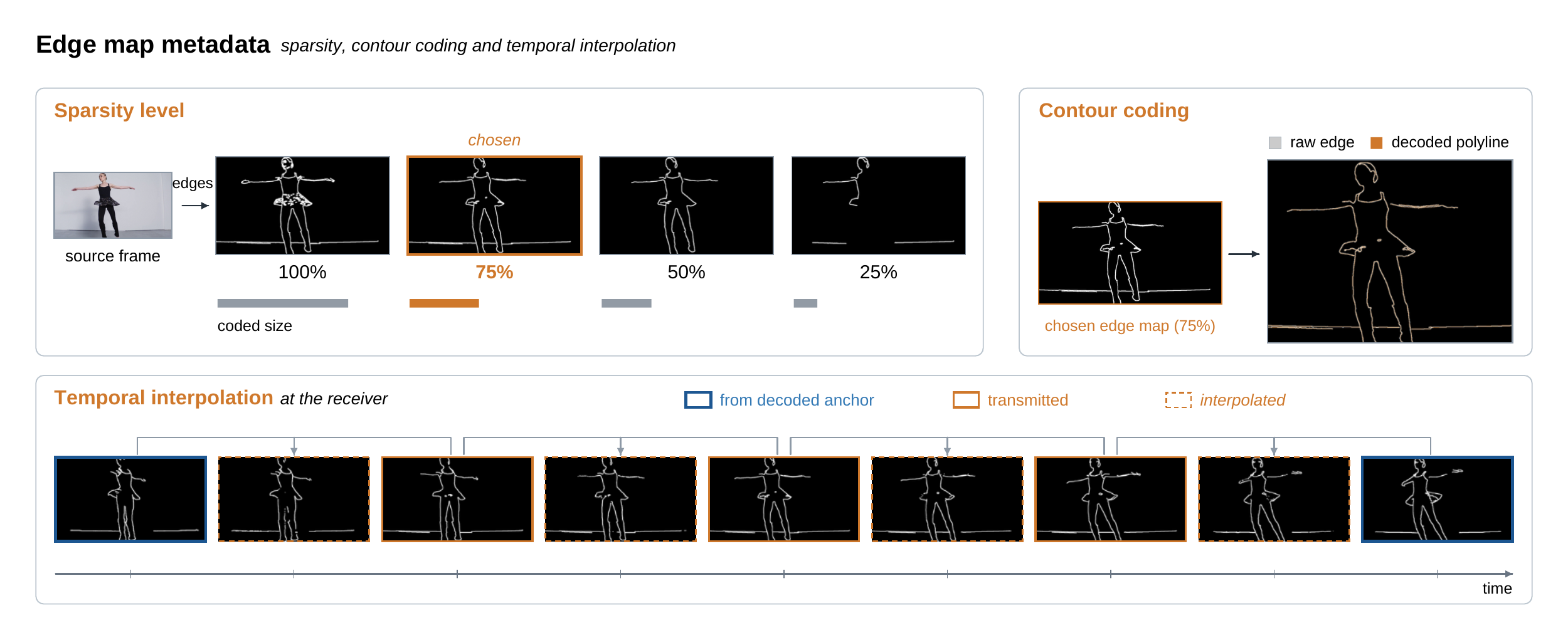}
\caption{Edge-map metadata: density levels (left), polyline coding (right) and receiver-side interpolation between the decoded-anchor and transmitted maps (bottom).}
\label{fig:edge}
\end{figure}

\paragraph{Experimental configurations.} Spatial and temporal factors are $s=4$ and $L=8$: nine $H\times W=720\times1280$ frames per interval, with $180\times320$ anchors. Value learning uses Average PSNR as $\Qk$ and anchors only at QP 37 as the reference. Metadata density levels are 100, 75, 50 and 25\%. For sparse configurations, $k$ counts transmitted interior maps: position 4 for $k=1$, and positions 2, 4, 6 for $k=3$. Both use the same coding and interpolation procedure, with endpoint maps derived from decoded anchors at zero metadata rate. The known positions for $k=3$ are therefore $\{0,2,4,6,8\}$. Dense actions transmit source-derived maps at all nine positions (\texttt{--canny\_source gt}), with each shared boundary encoded once per clip.

\paragraph{Sparsification.} Density level 100\% is the Canny map itself. For the lower levels the map is skeletonized, curves are merged at junctions by tangent continuity, ranked by the mean source gradient magnitude along the curve, and kept in rank order until the retained pixels reach the level's share of the skeleton pixels. Only positions that may be transmitted are sparsified.

\paragraph{Contour coding.} A binary map is thinned to a one-pixel skeleton (8-connectivity preserved), endpoint gaps of up to two pixels are closed, one-pixel junction spurs are removed, components smaller than three pixels are discarded, and the skeleton graph is decomposed into open paths and closed curves of at least five pixels. Each path is simplified by Ramer--Douglas--Peucker \citep{douglas1973rdp} with tolerance $\epsilon=1.5$\,px and the resulting vertices are written as a Rice-coded keypoint bitstream by the anchor-refinement contour codec \citep{yang2026contour}; the receiver reconstructs the map by drawing the polylines. The same coder with the same tolerance is used for edge maps of every density and for contours, so the bytes of every map are measured, not estimated. Sparse payload costs sum the coded sizes of the selected maps, plus 2 framing bytes per map in the fixed-budget protocol; dense costs use the \rev{per-map charges and} clip-level amortization in Appendix~\ref{app:billing}.

\paragraph{Temporal interpolation.} Given a configuration's known maps, each temporal gap is filled by TPS-Inbetween \citep{zhu2025tps}: a thin-plate-spline \citep{bookstein1989tps} motion model is fitted to point and line correspondences from GlueStick \citep{pautrat2023gluestick} between the two known maps, and the intermediate maps are synthesized. The matcher is frozen; the motion-fitting and synthesis stages were fine-tuned on Canny sequences of SportsSloMo training clips, starting from the released animation checkpoint. Endpoint maps derived from decoded anchors use bilinear $\times4$ upsampling followed by Canny. For every sparse configuration, this endpoint conditioning makes the interpolated evidence depend on anchor QP; completed sequences are cached per (metadata configuration, anchor QP). The synthesis stage is not bit-deterministic across rebuilds (identical rebuilds differ in about 3\% of interpolated edge pixels while the known positions are identical); every reported number \rev{outside Appendices~\ref{app:rev_transmission} and~\ref{app:rev_temporal}} uses the trees as built once and gated (nine maps per interval, binary, non-empty, transmitted positions identical across anchor QPs).

\paragraph{Skeleton and pose streams.} The 2D skeleton stream contains per-frame keypoint coordinates and confidence scores; the 3D-pose stream contains SMPL-X rotation and translation parameters. Each clip's complete record stream is zlib-compressed once. For a clip with $N$ complete intervals, covering $8N+1$ frames, its compressed size $S$ is amortized as $S/N$ bytes per interval. Equivalently, a measured per-frame size $b$ gives $b(8N+1)/N$ bytes per interval. Each selected pose action receives this clip-level amortized charge. The pooled payloads are 1,171\,B per interval for skeletons and 2,807\,B for skeleton plus 3D pose (Table~\ref{tab:rates}).

\revnumbersbegin
\begin{revblock}
\paragraph{Run-based packaging.}\label{app:rev_packaging} Skeleton and pose records are transmitted only for the intervals that select them. An interval selects the 2D skeleton stream when its action contains the 2D skeleton, and the 3D-pose stream when its action contains the 3D pose. A \emph{run} is a maximal sequence of consecutive intervals of a clip that select the same stream. A run of $r$ intervals forms one packet, a \emph{run packet}, over its $8r+1$ frames, with shared boundary frames sent once. Each packet decodes on its own. The action index signalled for each interval (Appendix~\ref{app:billing}) already tells the receiver which intervals a packet covers, so a packet needs no extra header. In a \emph{2D skeleton packet}, each frame carries 133 whole-body keypoints at integer-pixel precision, one visibility flag per keypoint that tells whether its confidence score is above 0.3, and one presence flag that tells whether the frame has a skeleton. Each frame is coded as the difference to the previous frame, and the first frame of a packet is coded on its own. The $x$ and $y$ differences (16-bit integers), the visibility flags and the presence flags form four streams, each compressed with zlib at level 9. In a \emph{3D-pose packet}, each frame carries the 55 SMPL-X joint rotations and the translation, both quantized to $10^{-3}$. They are coded as temporal differences in two zlib streams. Each 3D-pose packet also carries the body shape and expression (40\,B), the camera parameters (16\,B) and the frame count (2\,B) once.

\paragraph{Measured cost of run packets.} We compare the size of run packets with the clip-level amortized charge $S/N$ defined above. We measured 3,916 packets, coded from the 2D skeleton records of all 50 \hcmeta{} clips and the 3D-pose records of the 48 clips that have them. They include every whole-clip packet and every run in the allocations of \mvp{}, rates-only ridge, the item prior and the oracle on the 25-action grid, at ten budgets from 1 to 50\,KB per interval. Table~\ref{tab:rev_pack_sizes} compares the packet bytes of each stream with the charge of the same intervals, and gives the resulting change of the total rate. Packet sizes agree with the charge for whole clips and for the long runs that \mvp{} and rates-only ridge select. In the 2D skeleton column, one of the 18 allocations of \mvp{} and rates-only ridge lies outside the range: \mvp{} at 1.5\,KB per interval selects the stream in 20 intervals that form 9 runs, at $+40.7\%$. The oracle's selections are the most fragmented: 42.6\% of its 2D skeleton runs are single intervals, against 12.6\% for \mvp{} and rates-only ridge. The complete system validated in Appendix~\ref{app:rev_transmission} sends 1,767 run packets and bills each at its actual size.

\begin{table}[ht]
\centering\small
\caption{\rev{Run packets against the clip-level amortized charge on \hcmeta{}. The size columns give the difference between the packet bytes of an allocation and its charge, in percent of the charge, both summed over the intervals that select the stream. They cover the allocations in which at least 10 intervals select the stream. The 2D skeleton range of \mvp{} and rates-only ridge leaves out one such allocation, given in the text. The allocations of the item prior lie within these ranges. For whole clips, every interval selects the stream and each clip forms one packet. The last column gives the largest change of an allocation's total rate when packets replace the charge.}}
\label{tab:rev_pack_sizes}
\begin{tabular}{l|cc|c}
\toprule
\multirow{2}{*}{Selection} & \multicolumn{2}{c|}{Packets relative to the amortized charge} & \multirow{2}{*}{\shortstack{Largest change of total\\rate (\% of budget)}} \\
 & 2D skeleton & 3D pose & \\
\midrule
Whole clip & $+0.28\%$ & $+0.11\%$ & -- \\
\mvp{} and rates-only ridge & $-0.3\%$ to $+6.4\%$ & $+0.0\%$ to $+3.0\%$ & 1.12\% \\
Oracle & $+9.9\%$ to $+20.3\%$ & $+14.5\%$ to $+28.8\%$ & 1.97\% \\
\bottomrule
\end{tabular}
\end{table}
\end{revblock}

\revnumbersend

\section{The fixed receiver system}
\label{app:receiver}
Figure~\ref{fig:receiver} summarizes the architecture shared by the receiver configurations.

\paragraph{Architecture and conditioning.} The receiver is the CogVideoX-2B transformer (30 expert-transformer blocks, 30 attention heads of dimension 64, 16 latent channels, spatial patch size 2, 3D causal VAE with temporal compression 4) adapted to one-step restoration in the DOVE fashion \citep{chen2025dove}: the LQ interval is encoded, treated as the noisy latent at a fixed timestep, denoised in one forward pass, and decoded. The initial LQ interval is formed from the anchors: the two decoded anchors are upsampled to $1280\times720$ with bilinear interpolation and the seven interior frames are linear cross-fades. Every transmitted representation is rendered as a nine-frame image clip aligned with the interval, encoded by the same VAE, and its latent is appended to the video latent as an additional view; the transformer attends over all views, the one-step update is applied to the video view, and only the video view is decoded. Text conditioning uses a fixed empty prompt. Inference is deterministic. The VAE runs in fp16 with slicing and tiling.

\paragraph{Receiver configurations.} The fixed receiver system maps representation families to two pre-specified frozen checkpoints before valuation: one for 2D skeleton and 3D-pose views, and one for edges and contours. The pose configuration also handles \hcmeta{} anchors-only actions. The family-to-checkpoint mapping and all receiver parameters remain fixed during valuation, allocation and evaluation, including codec and general-video comparisons.

\paragraph{Training recipe.} Full fine-tuning of the transformer (1.69\,B trainable parameters; VAE and text encoder frozen), AdamW \citep{loshchilov2019adamw} with $\beta=(0.9,0.95)$, $\epsilon=10^{-8}$, learning rate $2\times10^{-5}$ constant after 100 linear warm-up steps, weight decay $10^{-4}$, gradient clipping at 0.1, fp16 mixed precision with DeepSpeed ZeRO-2 \citep{rajbhandari2020zero} and gradient checkpointing, batch size 1 per GPU on four A100-80GB (effective batch 4), nine-frame $720\times1280$ training intervals with anchors at positions 0 and 8 and the LQ scale $\times4$, pose-view dropout 0.3 so that any subset of the two views (including none) is in distribution, a pixel-space $L_2$ reconstruction objective, seed 42, and 16.4\,s per iteration. The edge/contour checkpoint uses the same architecture and aligned-view interface with edge conditioning.

\paragraph{Cost.} One interval costs 8.5\,GPU-seconds on an A100-40GB when three inference jobs share a GPU (about 10\,s alone); BF-STVSR costs 3.3\,s and AMT-S + DOVE Stage-1 6.3\,s per interval on the same hardware. Peak inference memory is 8.7\,GB per job. Offline valuation costs about 26\,GPU-hours for the twelve-action subset.

\section{Rate accounting, menus and allocation}
\label{app:billing}
\paragraph{Anchor codecs.} Anchors are the $320\times180$ frames at interval positions 0 and 8, obtained by bicubic $\times\frac14$ downscaling of the source (the pre-generated LR trees of the BF-STVSR protocol). \emph{Fixed budget}: the baselines receive the anchors coded losslessly with x264 in RGB 4:4:4 IPPP mode (QP 0) so that their decoded input is bit-identical to the LR frames, and the bytes of that per-clip stream define $B_0$ (\hcmeta{}: 76,470.7\,B per interval pooled; GoPro 87,542; Adobe240 82,786). \metast{} re-codes the same anchors with the same coder at the finest QP for which anchors plus metadata (plus 2 framing bytes per map and the selection side information) fit in $B_0$ for that clip. All fixed-budget results satisfy the reference budget for each clip. \emph{Rate--distortion}: anchors are coded with x264 (one I picture followed by P pictures, SEI and filler NAL units stripped) as
\begin{quote}\small\ttfamily ffmpeg -c:v libx264 -pix\_fmt yuv420p -preset medium -qp Q \textbackslash\\ \hspace{1.5em}-x264-params bframes=0:scenecut=0:keyint=infinite:ref=4\end{quote} \rev{The} \hcmeta{} plot ladder is QP $\{0,10,15,18,22,25,28,31,34,37\}$ and the menu uses $\{10,18,25,31,37\}$, whose anchor rates are 17,659, 8,084, 3,772, 1,764 and 803\,B per interval. The GoPro/Adobe240 plot ladder is QP $\{0,8,11,15,18,20,23,25,27,29\}$ and the menu uses $\{8,15,20,25,39\}$. QP 39 is an additional low-rate menu rung and is not part of the plotted anchor ladder. \emph{Direct compression} codes the full-resolution source sequence with the same x264 settings at QP 22--51 (H.264) or with vvenc low-delay P at QP 22--63 (H.266), strips SEI/filler, decodes, and scores the same intervals; the plotted curve is the upper convex hull of the measured points. \emph{H.266}: one chain per clip coded as
\begin{quote}\small\ttfamily vvencapp --preset medium --fps 3.75 --qp Q -rt none \textbackslash\\ \hspace{1.5em}--additional "PicReordering=0 GOPSize=8 NumRefPics=4"\end{quote}
running over its anchor pictures, decoded through vvdec to 10-bit YUV and converted to RGB; ladder QP $\{17,22,\dots,57\}$, menu QPs $\{17,27,37,47,57\}$ mapped from the H.264 menu by ladder index. H.266 uses a common anchor QP within each clip, while metadata configurations can vary across intervals.

\paragraph{Byte model of a sequence.} For allocation $\mathbf a=(a_0,\ldots,a_{N-1})$, the rate includes coded anchors, metadata and selection signalling. Anchor costs are measured from the constant-QP streams, including overhead. A shared picture is charged once if adjacent actions agree on QP, and once per distinct QP otherwise. Section~\ref{app:mixed_stream} evaluates this model using actual mixed-QP streams. Skeleton and pose costs follow the clip-level amortization in Appendix~\ref{app:coding}. For dense edges, every source-frame map is encoded once over the clip's $8N+1$ frames \rev{and charged its measured bytes when an interval first transmits it}; the sum of these map sizes is divided by $N$ to obtain the amortized interval cost \rev{of a uniform dense action}, so shared boundaries are counted once. All sparse configurations use the same billing rule: charge for the coded source-derived interior maps and their framing; endpoint maps derived from decoded anchors incur no metadata payload cost. Selection signalling uses $\lceil\log_2|\mathcal A|\rceil$ bits per interval, rounded to whole bytes per sequence (4 bits for 12 or 15 actions; 5 for 25). Table~\ref{tab:rates} lists the uniform actions.

\begin{table}[ht]
\centering\small
\caption{\hcmeta{} 25-action grid: bytes per interval of each action applied uniformly (anchors, transmitted metadata, total) and its Average PSNR. This full grid defines the predictor study in Table~\ref{tab:mvp}; the twelve-action subset of Figure~\ref{fig:rd} is listed below.}
\label{tab:rates}
\begin{tabular}{l|rr|r|c}
\toprule
Action & Anchor & Metadata & Total & PSNR (dB) \\
\midrule
anchors only, QP 37 & 803 & 0 & 803 & 27.10 \\
anchors only, QP 31 & 1,764 & 0 & 1,764 & 28.30 \\
anchors only, QP 25 & 3,772 & 0 & 3,772 & 29.25 \\
anchors only, QP 18 & 8,084 & 0 & 8,084 & 29.86 \\
anchors only, QP 10 & 17,659 & 0 & 17,659 & 30.12 \\
2D skeleton, QP 37 & 803 & 1,171 & 1,974 & 27.69 \\
2D skeleton, QP 31 & 1,764 & 1,171 & 2,935 & 29.10 \\
2D skeleton, QP 25 & 3,772 & 1,171 & 4,943 & 30.22 \\
2D skeleton, QP 18 & 8,084 & 1,171 & 9,254 & 30.97 \\
2D skeleton, QP 10 & 17,659 & 1,171 & 18,829 & 31.29 \\
2D skeleton + 3D pose, QP 37 & 803 & 2,807 & 3,611 & 27.74 \\
2D skeleton + 3D pose, QP 31 & 1,764 & 2,807 & 4,571 & 29.16 \\
2D skeleton + 3D pose, QP 25 & 3,772 & 2,807 & 6,579 & 30.29 \\
2D skeleton + 3D pose, QP 18 & 8,084 & 2,807 & 10,891 & 31.06 \\
2D skeleton + 3D pose, QP 10 & 17,659 & 2,807 & 20,466 & 31.38 \\
sparse edge (75\%, $k{=}3$), QP 37 & 803 & 10,253 & 11,057 & 28.19 \\
sparse edge (75\%, $k{=}3$), QP 31 & 1,764 & 10,253 & 12,017 & 29.58 \\
sparse edge (75\%, $k{=}3$), QP 25 & 3,772 & 10,253 & 14,025 & 30.66 \\
sparse edge (75\%, $k{=}3$), QP 18 & 8,084 & 10,253 & 18,337 & 31.39 \\
sparse edge (75\%, $k{=}3$), QP 10 & 17,659 & 10,253 & 27,912 & 31.71 \\
dense edge (100\%), QP 37 & 803 & 48,683 & 49,486 & 28.67 \\
dense edge (100\%), QP 31 & 1,764 & 48,683 & 50,447 & 30.39 \\
dense edge (100\%), QP 25 & 3,772 & 48,683 & 52,455 & 31.73 \\
dense edge (100\%), QP 18 & 8,084 & 48,683 & 56,767 & 32.60 \\
dense edge (100\%), QP 10 & 17,659 & 48,683 & 66,342 & 32.97 \\
\bottomrule
\end{tabular}
\end{table}

\begin{figure}[t]
\centering
\includegraphics[width=\textwidth]{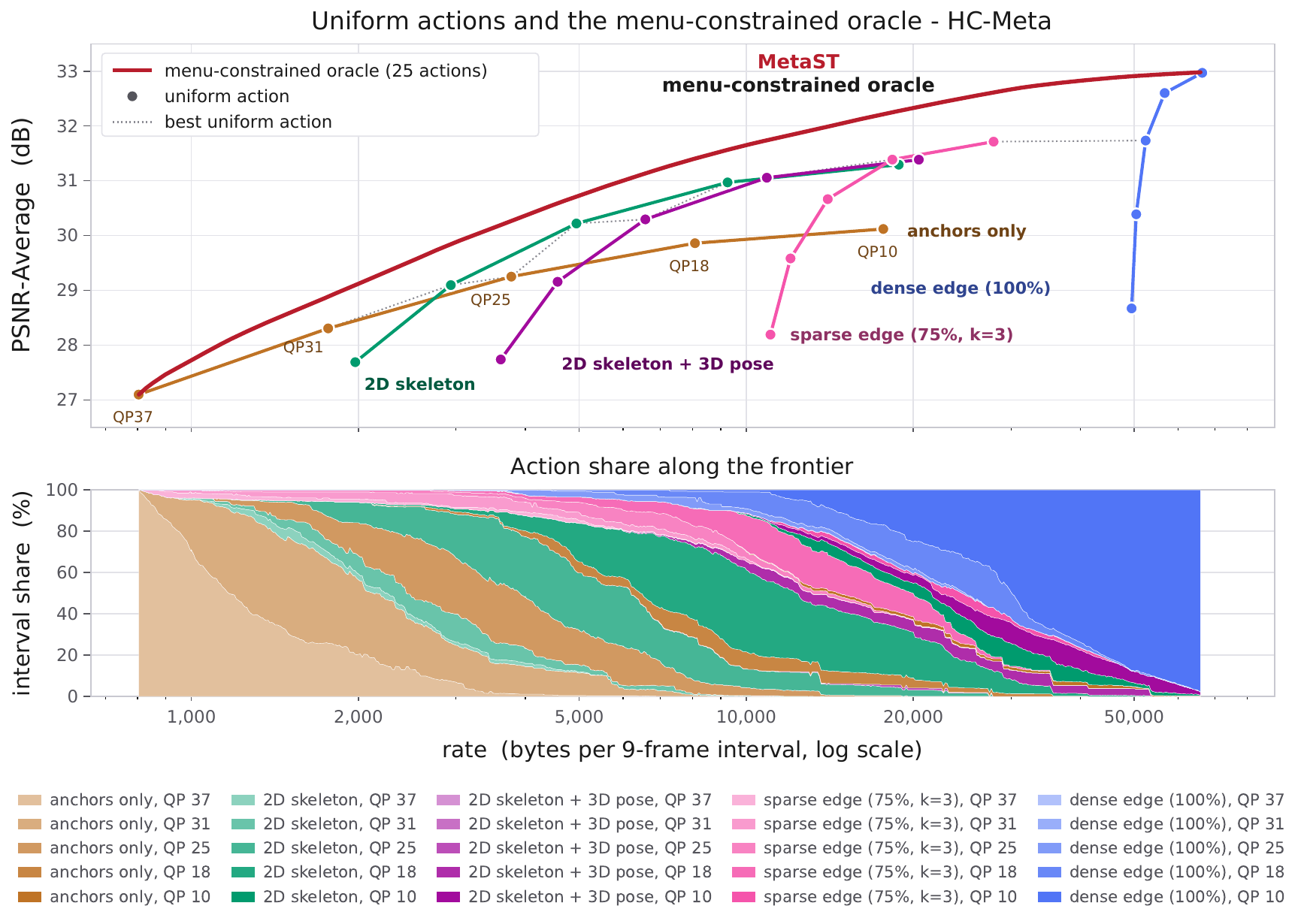}
\caption{Complete action-level legend for the allocation analysis of Figure~\ref{fig:alloc}. The plotted data are identical; this version retains every action label.}
\label{fig:alloc_full}
\end{figure}
\paragraph{Menu subset.} The twelve-action subset used for the codec curves and supplementary predictor analysis keeps the following combinations of metadata configuration and QP (dense edges at QP 10/18/25; skeleton+pose at QP 10; skeleton at QP 18/25/31; anchors only at QP 25/31/37; sparse edges at QP 18/25). The complete $5\times5$ grid (25 actions, 5-bit index) was allocated as well (Figure~\ref{fig:alloc}, Table~\ref{tab:rates}): its oracle frontier lies above the twelve-action frontier by at most 0.05\,dB (0.03\,dB on average over the log-rate range), the 13 complementary actions carry at most 24\% of the intervals at any budget (12\% on average), and three of them are never selected (dense edges at QP 37, skeleton + pose at QP 31 and 37). Primary representation-selection and value-learning results use the complete unpruned 25-action Cartesian grid; the twelve-action subset is used only for codec curves and supplementary analyses. The GoPro/Adobe240 menu uses sparse-edge configurations at 25\% density with $k\in\{1,3\}$ and at 75\% density with $k=3$ on anchor QPs $\{8,15,20,25,39\}$ with per-configuration QP bands (on Adobe240 extended by anchors-only actions at QP 20, 23, 25, 27, 29 and the one-map 25\% action at QP 25 and 39); the known positions of each sparse configuration follow Appendix~\ref{app:coding}.

\paragraph{Menu construction and evaluation scope.} The 12-action subset was chosen using oracle responses on the same 50 \hcmeta{} evaluation clips: a 61-action H.266 all-intra exact-DP study at 15 frontier points identified active metadata configurations and their contiguous QP bands. This selection precedes and is outside the predictor's cross-validation folds. The supplementary twelve-action predictor results are conditional on this menu. The primary study in Table~\ref{tab:mvp} uses the complete Cartesian grid, with no action pruning; both studies fit and select predictor models within training folds only.

\paragraph{Exact solver.} For each sequence the chain DP runs over intervals with the previous action as state at 1-byte budget resolution, with a lower (ceil) and upper (floor) rounding pass; sequences are merged with a budget ladder (resolutions 4, 16 and 64 bytes \rev{up to} 6, 20 and 66\,KB per interval), allocations are recovered by backtracking, every recovered allocation is re-billed exactly, and the certified gap between the lower staircase and its upper bound is reported (0 at every point of the \hcmeta{} frontier; 658 recovered points on the twelve-action menu between 804 and 65,864\,B per interval). For learned allocation and for every predictor ablation the same billing is used inside a Lagrangian chain DP (Viterbi with $|\mathcal A|$ states: 25 for the primary study and 12 for the supplementary study) swept over 4,001 log-spaced multipliers in $[10^{-8},10^{-1}]$\,dB/B; at a budget the feasible allocation with the largest exact bytes is taken, and its true quality is looked up. On the twelve-action menu, exact values passed through this solver are about 0.01\,dB below the exact staircase on average (maximum 0.09\,dB); each study measures all arms against its own exact oracle, with the menu-specific signalling cost.

\paragraph{Fixed-budget configurations on GoPro and Adobe240.} The tables use a fixed sparse-edge configuration for each row ($k\in\{1,3\}$ at source-map density 100\%), with anchor QP selected per sequence to meet $B_0$, including map framing and signalling. Figure~\ref{fig:qual_general} uses an adaptive $k=3$/dense variant with an anchor ladder that also includes VVC all-intra QP 0, 17 and 37 at the same $B_0$ (GoPro 32.45\,dB; Adobe240 30.79\,dB). Table~\ref{tab:main} reports uniform $k=3$ (32.34 and 30.73\,dB).

\subsection{Mixed-QP anchor-stream realization}
\label{app:mixed_stream}
We realize ten allocations on the reported H.264 frontier as predictive anchor streams, with one stream per clip. At a boundary shared by actions with different QPs, the stream encodes the picture once at the finer QP; subsequent P pictures reference the decoded history. The billing model instead charges that picture once per distinct QP using the constant-QP streams. Across the ten allocations, 1--32 shared pictures have differing adjacent QPs. The H.266 protocol fixes anchor QP per clip and has no such switches.

\paragraph{Encoding and calibration.} We use x264 0.164 with the same IPPP settings as the rate--distortion experiment (preset medium, no B pictures or scenecut, infinite keyframe interval and four references). Per-picture QPs are supplied through a QP file in CRF mode with \texttt{--aq-mode 0 --no-mbtree}; the initial I picture uses the assigned P-picture QP minus three, matching x264's constant-QP convention. On constant-QP sequences, this recipe reproduces the original streams within 0.1\% in bytes and 0.01\,dB in anchor PSNR. We then encode the allocated QP sequences, allowing references to cross QP switches.

\paragraph{Receiver evaluation.} For each budget, we decode the actual anchor streams and reconstruct all 900 intervals with their allocated actions. To isolate anchor-stream effects, sparse-edge completion retains the action's cached single-QP maps, including endpoint maps; the other metadata inputs and charges remain unchanged. The sequence-rate ratio in Table~\ref{tab:mixed_stream_full} therefore substitutes actual anchor bytes into the existing sequence bill. Quality compares these reconstructions with the action values measured from constant-QP anchors. Pooling the original action values reproduces each reported frontier marker within $10^{-3}$\,dB.

\begin{table}[t]
\centering\small
\caption{Mixed-QP anchor-stream evaluation over all 50 \hcmeta{} clips at each budget. Rate ratios are actual/billed for anchors, and actual anchors plus unchanged metadata and signalling charges/billed total for the sequence. PSNR columns are dataset means in dB; ``decoded'' uses the actual anchor streams with cached sparse-edge completion. The final column counts intervals whose Average PSNR changes by more than 0.5\,dB.}
\label{tab:mixed_stream_full}
\setlength{\tabcolsep}{4pt}
\renewcommand{\arraystretch}{1.15}
\begin{tabular}{r|cc|cc|cc|r}
\toprule
\multirow{2}{*}{Budget (B)} & \multicolumn{2}{c|}{Rate ratio} & \multicolumn{2}{c|}{Average PSNR} & \multicolumn{2}{c|}{Center PSNR} & \multirow{2}{*}{\shortstack{$|\Delta|>0.5$\\(of 900)}} \\
 & Anchor & Sequence & Model & Decoded & Model & Decoded & \\
\midrule
1,000 & 0.995 & 0.9949 & 27.676 & 27.648 & 28.203 & 28.174 & 28 \\
1,500 & 1.011 & 1.0097 & 28.539 & 28.471 & 29.123 & 29.037 & 54 \\
2,500 & 1.023 & 1.0192 & 29.487 & 29.459 & 30.153 & 30.111 & 43 \\
4,000 & 1.012 & 1.0093 & 30.333 & 30.316 & 31.029 & 31.002 & 15 \\
6,000 & 1.004 & 1.0025 & 30.978 & 30.965 & 31.743 & 31.726 & 8 \\
8,999 & 0.999 & 0.9993 & 31.517 & 31.520 & 32.254 & 32.254 & 5 \\
13,999 & 0.998 & 0.9991 & 31.968 & 31.967 & 32.666 & 32.664 & 1 \\
20,998 & 0.995 & 0.9977 & 32.357 & 32.358 & 33.011 & 33.012 & 0 \\
32,997 & 0.996 & 0.9980 & 32.717 & 32.718 & 33.354 & 33.355 & 0 \\
49,998 & 0.997 & 0.9989 & 32.908 & 32.908 & 33.511 & 33.511 & 0 \\
\bottomrule
\end{tabular}
\end{table}

\paragraph{Rate and quality agreement.} Actual anchor bytes differ from their billed values by $-0.5$ to $+2.3\%$. With metadata charges unchanged, the sequence-rate difference is $-0.51$ to $+1.92\%$. The dataset Average PSNR changes by less than 0.07\,dB at every budget, and Center PSNR by less than 0.09\,dB. The larger changes occur at low rates, where switches are more frequent and finer-QP pictures can reference coarser reconstructions. Up to 54 of 900 intervals change by more than 0.5\,dB at a low-rate budget; none do at the three highest budgets. Thus the aggregate rate--quality agreement coexists with localized sensitivity to predictive coding context.

\revnumbersbegin

\begin{revblock}
\subsection{\texorpdfstring{\rev{Complete-transmission validation}}{Complete-transmission validation}}
\label{app:rev_transmission}
Appendix~\ref{app:mixed_stream} re-encodes the anchors, while the validation in this subsection codes and decodes every transmitted component. It runs the \emph{complete system}, sender and receiver, end to end on the 25-action grid and all 900 \hcmeta{} intervals.

\paragraph{Policies and budgets.} Four policies choose the allocations. \mvp{}, rates-only ridge and the item prior use their out-of-fold predictions from the first cross-validation repeat (Appendix~\ref{app:mvp}) and the Lagrangian sweep of Appendix~\ref{app:billing}. The fourth policy is the menu-constrained oracle of Section~\ref{sec:alloc} on the same grid. We call it the \emph{original constrained oracle policy}. Each policy runs at ten budgets from 1 to 50\,KB per interval: 1, 1.5, 2.5, 4, 6, 9, 14, 21, 33 and 50\,KB. A policy at a budget is an \emph{operating point}, so there are 40 operating points.

\paragraph{Transmitted data.} For each operating point, the sender writes one \emph{container} per clip, which holds everything it transmits for that clip. The anchors form one H.264 stream with per-picture QPs, coded as in Appendix~\ref{app:mixed_stream}. Five signalling bits per interval give the action. Transmitted edge maps are stored as their coded payloads, and skeleton and pose records as the run packets of Appendix~\ref{app:rev_packaging}. Length fields frame the anchor stream and the packets, and this framing adds under 0.6\,B per interval at every operating point. The \emph{actual rate} of an operating point is the total size of its 50 containers divided by the 900 intervals, so signalling and framing are counted.

\paragraph{Receiver.} The receiver rebuilds every input from the container and fixed shared settings, such as the action menu, the codecs and the models. It decodes the anchor stream, and it decodes the transmitted edge maps from their coded payloads. For sparse-edge intervals, it recomputes the endpoint maps from the decoded anchors, and with them the completed edge maps (Appendix~\ref{app:coding}). It decodes the run packets and renders the skeleton and pose views from them. The fixed receiver system then reconstructs the intervals from these inputs.

\paragraph{Budget and re-solving.} Each policy first solves its allocation under the byte model of Appendix~\ref{app:billing}, with the budget as the target rate. On actual container bytes, 22 of the 40 operating points first exceed their budget, by at most 3.75\%. While the actual rate exceeds the budget, the sender multiplies the target rate by the budget divided by the actual rate, re-solves the allocation and, if the allocation changes, re-encodes the containers. The 22 points need one to four re-encodings. All 40 operating points then lie within budget, and we call their allocations \emph{final}.

\paragraph{Measures.} The actual Average PSNR of an operating point is that of the reconstructions from the rebuilt inputs. The \emph{model PSNR} of a final allocation is its Average PSNR under the action values measured from constant-QP anchors, as in the Model columns of Table~\ref{tab:mixed_stream_full}. Regret is the actual Average PSNR of the original constrained oracle policy minus that of the policy at the same budget. Brackets are 95\% intervals from a bootstrap over the 32 clip groups of Appendix~\ref{app:mvp}, stratified by source subset, with 20,000 resamples and the final allocations held fixed.

\begin{table}[ht]
\centering\small
\caption{\rev{Complete-transmission validation on \hcmeta{}: the final operating points of the four policies at the ten budgets from 1 to 50\,KB per interval. The rate and PSNR columns give ranges over the budgets. Regret is the mean over the budgets against the original constrained oracle policy, with its 95\% interval in brackets.}}
\label{tab:rev_tx_summary}
\setlength{\tabcolsep}{6pt}
\renewcommand{\arraystretch}{1.1}
\begin{tabular}{l|ccc}
\toprule
Policy & \shortstack{Actual rate\\(\% of budget)} & \shortstack{Average PSNR,\\actual $-$ model (dB)} & \shortstack{Mean regret\\(dB)} \\
\midrule
\mvp{} & 97.5--99.9 & $-0.062$ to $+0.001$ & 0.124 $[0.051,0.209]$ \\
Rates-only ridge & 97.2--100.0 & $-0.081$ to $-0.012$ & 0.183 $[0.094,0.285]$ \\
Item prior & 96.9--100.0 & $-0.095$ to $-0.012$ & 0.220 $[0.127,0.339]$ \\
Original constrained oracle policy & 99.3--100.0 & $-0.116$ to $-0.013$ & reference \\
\bottomrule
\end{tabular}
\end{table}

\paragraph{Quality and regret.} Table~\ref{tab:rev_tx_summary} reports the final operating points. \mvp{} has the lowest regret of the three value models. On the complete system, \mvp{} exceeds rates-only ridge by $+0.060$\,dB $[-0.027,+0.151]$ in actual Average PSNR, averaged over the ten budgets, and by $+0.055$\,dB in model PSNR. The two margins differ by $+0.004$\,dB $[-0.011,+0.023]$. This comparison covers ten budgets of one cross-validation repeat. The paired test of Table~\ref{tab:mvp} (Section~\ref{sec:learned}), over 658 budgets and five repeats, remains the significance test.\end{revblock}

\begin{revblock}
\subsection{\texorpdfstring{\rev{Temporal consistency at interval boundaries}}{Temporal consistency at interval boundaries}}
\label{app:rev_temporal}
We measure temporal consistency at all 850 interval boundaries of \hcmeta{}, where two separately reconstructed intervals meet and the action can change. We use the final reconstructions of the complete system for the 20 operating points of \mvp{} and rates-only ridge at the ten budgets (Appendix~\ref{app:rev_transmission}). Brackets are 95\% intervals from the bootstrap used there.

\paragraph{Frame pairs.} The output video takes positions 0--7 from every interval, as in the scoring of Appendix~\ref{app:baselines}. A \emph{boundary pair} is position 7 of one interval followed by position 0 of the next. The 20 operating points give 17,000 boundary pairs. The \emph{control pair} of a boundary is positions 7 and 8 of its first interval. It shows the same two source frames, both reconstructed within one interval. \emph{Interior pairs} are positions 3 and 4 and positions 6 and 7 of every interval.

\paragraph{Metrics.} We use the \emph{warping error} of \citet{lai2018blind} in its $L_1$ form: the mean absolute difference between two consecutive frames after one is warped onto the other with optical flow. We compute the flow on the source frames with RAFT \citep{teed2020raft} and average over the pixels whose forward and backward flows agree. The \emph{excess warping error} is the warping error of the output frames minus that of the source frames, which leaves the error that the reconstruction adds. The \emph{flicker error} is the mean absolute difference between the output's and the source's frame-to-frame change. The \emph{seam} is the mean absolute difference between the two reconstructions of a shared boundary frame, position 8 of one interval and position 0 of the next. These errors are in luma levels on the 0--255 scale of 8-bit video. The \emph{LPIPS change} is the LPIPS distance \citep{zhang2018lpips} between two consecutive output frames minus that between the source frames.

\paragraph{Switches.} A \emph{switch} is a boundary whose two intervals use different actions. An \emph{anchor-QP} switch changes the anchor QP only. A \emph{metadata-configuration} switch changes the metadata configuration within one receiver checkpoint. A \emph{receiver-checkpoint} switch moves between the two frozen checkpoints of the fixed receiver system (Appendix~\ref{app:receiver}). At every boundary, we subtract a metric's value on the control pair from its value on the boundary pair. The \emph{extra error} of a switch is this difference minus its mean over the no-switch boundaries of the same clip and operating point.

\begin{table}[ht]
\centering\small
\caption{\rev{Switches at the interval boundaries of \hcmeta{} by type. Shares are of the 8,500 boundaries of each value model over the ten budgets. The extra error of a switch is relative to the no-switch boundaries of the same clip and operating point, in luma levels with 95\% intervals in brackets, for \mvp{} and rates-only ridge pooled.}}
\label{tab:rev_temp_switch}
\setlength{\tabcolsep}{4pt}
\begin{tabular}{@{}l|cc|cc@{}}
\toprule
 & \multicolumn{2}{c|}{Share of boundaries} & \multicolumn{2}{c}{Extra error of a switch} \\
Switch type & \mvp{} & Rates-only ridge & Excess warping error & Flicker error \\
\midrule
Anchor QP only & 1.38\% & 1.38\% & $+0.165$ $[+0.097,+0.210]$ & $+0.152$ $[+0.080,+0.194]$ \\
Metadata configuration & 2.61\% & 0.08\% & $+0.157$ $[+0.126,+0.195]$ & $+0.103$ $[+0.062,+0.150]$ \\
Receiver checkpoint & 2.09\% & 0.95\% & $+0.245$ $[+0.155,+0.353]$ & $+0.191$ $[+0.113,+0.278]$ \\
\bottomrule
\end{tabular}
\end{table}

\paragraph{Results.} Unless a value model is named, values are pooled over the 20 operating points. At boundaries without a switch, the excess warping error of the boundary pair is 0.78 levels $[0.60,0.97]$ above that of the interior pairs of the same clip and operating point. The control pairs show that 82\% of this step appears only when the second frame comes from the next interval's separate reconstruction. The seam is 1.67 levels without a switch and 1.71 levels with one. Switches occur at 6.1\% of the boundaries for \mvp{} and at 2.4\% for rates-only ridge. A switch adds a further 0.16--0.25 levels of excess warping error and 0.10--0.19 levels of flicker error (Table~\ref{tab:rev_temp_switch}). The same comparison gives an extra LPIPS change of 0.002--0.011.%
\end{revblock}

\revnumbersend

\section{Allocation objective and dynamic programs}
\label{app:allocation}
\paragraph{Common-reference invariance.} Let $Q_i(a)=\Qk(X_i,\hat X_i^a)$. For any feasible action sequence,
\begin{equation}
\sum_i V_i(a_i)=\sum_i Q_i(a_i)-\sum_i Q_i(a_0).
\end{equation}
The reference term does not depend on the chosen actions. Maximizing value is therefore equivalent to maximizing summed reconstruction quality under the same rate constraint. The fixed receiver system, scored frames and rate model remain unchanged across candidate allocations. We use Average PSNR as $\Qk$, a mean of frame-level PSNR scores; each interval contributes the same number of scored frames, so maximizing the sum of interval qualities also maximizes this dataset mean.

\paragraph{Constrained dynamic program.} The menu-constrained oracle is the exact measured-value optimum within the fixed candidate action space and stated sequence rate model of~\eqref{eq:alloc}. For integer costs, let $F_i(b,a)$ be the largest cumulative value through interval $i$, with billed rate at most $b$ and final action $a$. The recurrence is
\begin{equation}
F_i(b,a)=V_i(a)+\max_{a'\in\mathcal A:\,r_i(a',a)\leq b}
F_{i-1}\bigl(b-r_i(a',a),a'\bigr).
\label{eq:dp}
\end{equation}
The start state has zero value, infeasible states have value $-\infty$, and the menu-constrained optimum is $\max_a F_{N-1}(B,a)$. Backtracking recovers the actions. A codec constraint is enforced by allowing only legal transitions or by conditioning the chain on a shared codec setting. Multiple clips form independent chains whose rate--value frontiers can be combined under an aggregate budget. The fixed-budget protocol instead enforces a separate reference budget for each clip.

When billed costs are fractional, floor and ceiling passes provide bounds for the discretized search. The recovered allocations are checked against the original billing model, including sequence-level rounding of signalling. The certified gap is zero at every reported \hcmeta{} menu-constrained oracle point.

\paragraph{Lagrangian dynamic program.} With predicted values and fixed $\lambda$, the budget dimension is removed:
\begin{equation}
H_i(a;\lambda)=\hat V_i(a)+\max_{a'\in\mathcal A}
\left[H_{i-1}(a';\lambda)-\lambda r_i(a',a)\right].
\label{eq:viterbi}
\end{equation}
This is exact for the penalized problem at that multiplier, under the allowed transitions. The sweep produces a set of candidate sequences; for the reported predictor experiments, the feasible candidate with the largest billed rate is selected at each requested budget, following the original evaluation protocol. A finite sweep need not recover every supported point, and even an exhaustive multiplier search need not recover unsupported points of a discrete constrained frontier. On the twelve-action subset, passing measured values through the same sweep gives mean regret of about 0.01\,dB and maximum regret of 0.09\,dB relative to the budget-indexed oracle. Regret to each menu's exact oracle includes the sweep's optimization error as well as prediction error.

\paragraph{Local learning scores and global allocation.} The action costs $c_i(a)$ used in Equation~\ref{eq:choice} are the local costs used to construct the training rate--value frontiers. They provide a listwise preference target over the candidates of one interval. At deployment, Equations~\ref{eq:alloc} and~\ref{eq:viterbi} use the transition costs $r_i(a',a)$, which also account for shared boundaries. Thus, the listwise term is a surrogate for allocation preferences, while the dynamic program enforces the sequence-level rate model.

\paragraph{Prediction error and decision quality.} To prove~\eqref{eq:regret_bound}, add and subtract the predicted sums at $\mathbf a^*$ and $\hat{\mathbf a}$. Each prediction-error sum is bounded by $\sum_i\epsilon_i$, and the predicted-value difference is at most $\eta$. The latter follows from the assumed optimization gap because $\mathbf a^*$ is feasible under the same budget. This is a deterministic statement about a fixed candidate set and rate model. The experiments directly measure allocation regret rather than estimating a uniform prediction-error bound.

\section{Metadata Value Predictor: inputs, model, training and validation}
\label{app:mvp}
\paragraph{Labels.} For every interval and action, $V_i(a)$ is the Average PSNR difference between its receiver reconstruction and the anchors-only reference at QP 37, from the same exhaustive runs that define the menu-constrained oracle. The predictor inputs contain no receiver reconstruction.

\paragraph{Inputs.} Per (interval, action), 22 continuous features and two one-hot codes (metadata configuration, 5; QP, 5), z-scored on the training fold: $\log$ anchor bytes at the action's QP; $\log(1+\text{metadata bytes})$; $\log$ of the action's rate relative to the reference; QP$/51$; seven metadata-configuration descriptors (sparse density, sparse $k$, dense flag, anchors-only flag, pose-receiver flag, skeleton flag, 3D-pose flag); $\log$ reference rate of the interval; $\log$ ratio of the \rev{lowest-QP} anchor to the reference; Y-PSNR of the decoded anchor at the action's QP against the clean LR anchor; payload density (fraction of edge pixels in the transmitted maps) and payload overlap (fraction of payload pixels where the source differs from naive linear interpolation by more than 10/255); and six interval scalars: motion energy, PSNR of linear interpolation for frames 1--7, source Canny density, mean gradient magnitude, and bicubic-upsampling PSNR of the two anchors. Features read only the source frames, the clean LR frames, the decoded anchors at the five QPs, the dense edge payload and the pose renderings; extraction takes 75\,s for the 900 intervals on 16 CPU workers.

\paragraph{Model and loss.} $g_\theta$: Linear($32\to64$), SiLU, Dropout(0.1), concatenation with the mean of the hidden vector over the interval's candidate actions ($25$ in the primary study), Linear($128\to64$), SiLU, Linear($64\to1$) initialized to zero, so training starts from the item prior. Prediction follows~\eqref{eq:mvp}. Loss~\eqref{eq:loss} with smooth-$L_1$ ($\delta=0.1$), $\lambda_{\mathrm{dec}}=0.2$ and $\tau=0.1$ (a listwise softmax cross-entropy in the sense of \citet{cao2007listnet}), and $\Lambda$ the 10th, 30th, 50th, 70th and 90th percentiles of the positive slopes of the per-interval rate--value convex hulls of the training intervals. AdamW, learning rate $10^{-3}$, weight decay $10^{-4}$, gradient clipping 1.0, batches of 8 intervals (all candidate actions per interval), up to 200 epochs with checkpoints every 5 epochs; the epoch is chosen by inner four-fold early stopping on the inner out-of-fold allocation regret (three-point smoothed, earliest minimum), after which the model is retrained on the whole training fold. Training and evaluation use CPUs.

\paragraph{Validation.} Intervals from one clip remain together. Groups are consecutive-clip-id blocks (gap $>10$) for SportsSloMo and video identifiers for Pexels: 16 groups per source subset, covering 207 and 693 intervals. Five repeats of stratified grouped five-fold cross-validation (147--245 intervals per fold; seeds 20260920--20260924) produce out-of-fold predictions. The primary study uses the unpruned $5\times5$ grid. The prior, normalization, training slopes, early stopping and ridge penalties are fitted within training folds. Regret is the oracle PSNR minus the true PSNR of the allocation selected from predictions, averaged over the evaluated budgets of the corresponding frontier. Both candidate sets use identical folds, model-specific features, optimization protocol and seeds. The supplementary twelve-action study evaluates 658 budgets and retains its original results.

\paragraph{Comparators.} The \emph{item prior} uses training-fold mean values per action. \emph{Rates-only ridge} uses 36 rate features, with its penalty selected by inner out-of-fold allocation regret. \emph{Ridge on \mvp{} inputs} uses the same 22 continuous descriptors and metadata-configuration/QP codes as \mvp{}. The \emph{permutation control} reassigns \mvp{} predictions across source intervals within each fold. All arms use the same Lagrangian sweep and exact rate recomputation. No predictor arm calls the receiver at deployment.

\begin{table}[t]
\centering\small
\caption{Complete predictor results on the unpruned 25-action grid. Regret and BD-PSNR are in dB; BD-PSNR is relative to the exact oracle within this grid and the stated sequence rate model. Rank correlation measures action-value ordering within an interval.}
\label{tab:mvp_full}
\label{tab:mvp_diagnostics}
\setlength{\tabcolsep}{5pt}
\begin{tabular}{l|ccccc}
\toprule
Value model & Mean regret & 90th pct. & Gain recovered & BD-PSNR & Rank corr. \\
\midrule
Item prior & 0.2515 & 0.441 & 65.0\% & $-0.250$ & 0.907 \\
Rates-only ridge & 0.2200 & 0.412 & 69.3\% & $-0.219$ & 0.932 \\
Ridge on \mvp{} inputs & 0.2295 & 0.342 & 68.1\% & $-0.228$ & 0.921 \\
\mvp{}, permuted & 0.3488 & 0.489 & 51.4\% & $-0.347$ & 0.876 \\
\textbf{\mvp{}} & \textbf{0.1480} & \textbf{0.216} & \textbf{79.4\%} & $\mathbf{-0.147}$ & \textbf{0.951} \\
\bottomrule
\end{tabular}
\end{table}

\paragraph{Full-grid significance and decision quality.} We use 2,000 paired bootstrap resamples, stratified over the 32 clip groups, re-solving allocations for each resample. On the complete 25-action grid, the mean-regret reduction from rates-only ridge to \mvp{} is 0.072\,dB, with a paired 95\% interval of $[0.031,0.122]$\,dB. All resamples favour \mvp{}. This satisfies the pre-specified criterion: a positive lower confidence bound and a point improvement of at least 0.05\,dB. The 90th-percentile regret falls from 0.412 to 0.216\,dB, and the per-interval rank correlation rises from 0.932 to 0.951. Permuting predictions raises mean regret to 0.3488\,dB, supporting the role of source-dependent valuation. The full-grid predictor study takes 1,049\,s on CPUs.

\begin{table}[t]
\centering\small
\caption{Supplementary predictor results on the benchmark-derived twelve-action subset. Regret is in dB; gain recovered is relative to the best uniform action; BD-PSNR is relative to the exact oracle within this subset and the stated sequence rate model.}
\label{tab:mvp_subset}
\setlength{\tabcolsep}{7pt}
\begin{tabular}{l|ccc}
\toprule
Value model & Mean regret & Gain recovered & BD-PSNR \\
\midrule
Item prior & 0.2245 & 67.7\% & $-0.223$ \\
Rates-only ridge & 0.2193 & 68.4\% & $-0.218$ \\
Ridge on \mvp{} inputs & 0.2303 & 66.8\% & $-0.229$ \\
\textbf{\mvp{}} & \textbf{0.1368} & \textbf{80.3\%} & $\mathbf{-0.136}$ \\
\bottomrule
\end{tabular}
\end{table}

\paragraph{Complementary twelve-action analysis.} The subset uses the same features, repeated grouped cross-validation and optimization protocol. Table~\ref{tab:mvp_subset} reports 0.1368\,dB regret and 80.3\% gain recovered for \mvp{}. Its reduction from rates-only ridge is 0.0825\,dB, with a paired 95\% interval of $[0.049,0.123]$\,dB. Permuting predictions raises regret to 0.291\,dB, exceeding the prior by about 0.067\,dB, with a 95\% interval of $[0.022,0.121]$\,dB. Both candidate sets support learned, source-dependent valuation; the full-grid results establish this benefit directly over all combinations of metadata configuration and QP.

\begin{table}[t]
\centering\small
\caption{Supplementary regret by rate band on the twelve-action \hcmeta{} subset (dB; lower is better). Parentheses give the number of evaluated budgets. Learning brings its largest improvement over rates-only ridge in the 2--10\,KB band.}
\label{tab:mvp_bands}
\setlength{\tabcolsep}{7pt}
\begin{tabular}{l|cccc}
\toprule
Value model & $<2$ KB (137) & 2--10 KB (243) & 10--30 KB (165) & $>30$ KB (113) \\
\midrule
Item prior & 0.236 & 0.307 & 0.216 & 0.045 \\
Rates-only ridge & 0.187 & 0.337 & 0.190 & 0.049 \\
\textbf{\mvp{}} & \textbf{0.112} & \textbf{0.186} & \textbf{0.151} & \textbf{0.042} \\
\bottomrule
\end{tabular}
\end{table}

\paragraph{Rate dependence on the subset.} Table~\ref{tab:mvp_bands} partitions the twelve-action analysis into four rate bands. At 2--10\,KB, \mvp{} reduces regret relative to rates-only ridge from 0.337 to 0.186\,dB (45\%). Maximum regret across the subset's frontier falls from 0.53 to 0.28\,dB. Above 30\,KB, all three models approach the oracle as dense edges become broadly affordable. The twelve-action run takes 838\,s on CPUs. These rate-band measurements complement the aggregate full-grid evaluation in Table~\ref{tab:mvp}.

\revnumbersbegin
\begin{revblock}
\subsection{\texorpdfstring{\rev{Realized \mvp{} allocation and separation of gains}}{Realized MVP allocation and separation of gains}}
\label{app:rev_gains}
This subsection separates three gains on \hcmeta{} with H.264 anchors: the system gain at the reference budget, the gain of adaptive allocation over the best uniform action and the increment of \mvp{} over rates-only ridge. All values are Average PSNR in dB over the 50 clips (900 intervals). Brackets are 95\% intervals from the group-stratified paired bootstrap of this appendix over the 32 clip groups.

\paragraph{System gain.} The 3.0\,dB system gain of Section~\ref{sec:main} (Table~\ref{tab:main}) compares the complete \metast{} system with BF-STVSR~+~$\mathcal{L}_{\mathrm{RAFT}}$, the strongest pixel-only baseline, at the reference budget $B_0$. \metast{} uses one fixed metadata configuration there. To split this gain, we evaluate a third system at $B_0$: the \metast{} receiver with the lossless anchors of the baselines and no metadata. It uses the receiver configuration that serves anchors-only actions (Section~\ref{sec:receiver}). BF-STVSR~+~$\mathcal{L}_{\mathrm{RAFT}}$ reaches 29.628\,dB. The \metast{} receiver without metadata reaches 30.234\,dB, a gain of $+0.61$\,dB $[+0.30,+0.91]$. \metast{} with edge maps reaches 32.65\,dB, a further $+2.42$\,dB.

\paragraph{Gain of adaptive allocation.} The second gain is measured on the 25-action grid under the sequence rate model of Appendix~\ref{app:billing}. At each budget, we compare two allocations, with the oracle as the upper bound. The \emph{best uniform action} is the single action that, used for every interval, gives the highest PSNR within the budget. It is chosen in hindsight among the uniform actions of Table~\ref{tab:rates}, so its PSNR is a staircase in the budget. Each bootstrap resample re-selects it. The \emph{realized \mvp{} allocation}, denoted \metast{}~+~\mvp{}, is the allocation whose regret Table~\ref{tab:mvp} reports. It is selected from the values that \mvp{} predicts for each clip group with a model that was not trained on that group (the out-of-fold predictions of this appendix). The selected actions are scored with their measured reconstructions and billed with the same rate model. Results are averaged over the five cross-validation repeats.

\begin{table}[ht]
\centering\small
\caption{\rev{Realized \mvp{} allocation on the 25-action grid (\hcmeta{}, H.264 anchors): Average PSNR in dB at six budgets. The last column is the gain of \metast{}~+~\mvp{} over the best uniform action with its 95\% interval.}}
\label{tab:rev_gain_budgets}
\setlength{\tabcolsep}{7pt}
\begin{tabular}{c|ccc|c}
\toprule
\shortstack{Budget\\(KB per interval)} & \shortstack{Best uniform\\action} & \shortstack{\metast{} + \mvp{}\\(realized)} & \shortstack{Oracle\\(upper bound)} & \shortstack{\mvp{} $-$ best\\uniform action} \\
\midrule
1.0 & 27.10 & 27.68 & 27.72 & $+0.58$ $[+0.23,+0.88]$ \\
2.5 & 28.30 & 29.33 & 29.54 & $+1.03$ $[+0.62,+1.52]$ \\
6.0 & 30.22 & 30.84 & 31.01 & $+0.62$ $[+0.30,+1.01]$ \\
14 & 31.06 & 31.79 & 31.99 & $+0.73$ $[+0.39,+1.17]$ \\
33 & 31.71 & 32.64 & 32.73 & $+0.93$ $[+0.71,+1.18]$ \\
50 & 31.71 & 32.86 & 32.91 & $+1.15$ $[-0.01,+1.24]$ \\
\bottomrule
\end{tabular}
\end{table}

Table~\ref{tab:rev_gain_budgets} reports six budgets, and Table~\ref{tab:rev_gain_mean} the mean over the 658 budgets of Table~\ref{tab:mvp}, from 0.8 to 66\,KB per interval. The per-budget interval of the gain of \metast{}~+~\mvp{} excludes zero at every budget from 1.03 to 45.9\,KB. The dotted curve of Figure~\ref{fig:alloc} connects the best uniform actions linearly in log rate. This envelope of uniform actions lies on or above the staircase at every budget, so it is a stricter reference. Figure~\ref{fig:alloc}, Section~\ref{sec:setup} and Table~\ref{tab:mvp} call this envelope the best uniform action, and gain recovered is normalized from it to the oracle. Against this envelope, the mean gain of \metast{}~+~\mvp{} is $+0.57$\,dB $[+0.32,+0.82]$.

\paragraph{Anchors-only menu.} To separate the gain of adaptive allocation from the value of metadata, we repeat the same comparison on the anchors-only part of the menu, the five anchors-only actions of Table~\ref{tab:rates}. This is an otherwise identical pixel-only system, in which the allocation chooses the anchor QP of each interval. The receiver configuration, the predictions of \mvp{}, the budgets and the rate model with its signalling stay the same. Table~\ref{tab:rev_gain_mean} lists both menus. Metadata adds 0.80\,dB $[0.55,1.09]$ to the best uniform action and 1.30\,dB $[0.87,1.85]$ to \mvp{} allocation. Together, metadata and \mvp{} allocation place \metast{}~+~\mvp{} 1.64\,dB $[1.24,2.15]$ above the best uniform action of the pixel-only system.

\begin{table}[ht]
\centering\small
\caption{\rev{Adaptive allocation by value model and action menu (\hcmeta{}, H.264 anchors): Average PSNR in dB, mean over the 658 budgets. Gains are relative to the best uniform action of the same menu, with 95\% intervals in brackets.}}
\label{tab:rev_gain_mean}
\setlength{\tabcolsep}{7pt}
\begin{tabular}{ll|cc}
\toprule
Action menu & Allocation & PSNR & \shortstack{Gain over the best\\uniform action} \\
\midrule
Anchors and metadata & Best uniform action & 29.86 & reference \\
(25 actions) & Item prior & 30.60 & $+0.74$ \\
 & Rates-only ridge & 30.63 & $+0.77$ \\
 & \mvp{} & 30.70 & $+0.84$ $[+0.62,+1.08]$ \\
 & Oracle (upper bound) & 30.85 & $+0.99$ \\
\midrule
Anchors only & Best uniform action & 29.06 & reference \\
(5 actions) & \mvp{} & 29.40 & $+0.34$ $[+0.27,+0.39]$ \\
\bottomrule
\end{tabular}
\end{table}

\paragraph{Increment of \mvp{} over rates-only ridge.} Table~\ref{tab:rev_gain_mean} also gives the allocation with the item prior and with rates-only ridge as value models. The third gain is the step from rates-only ridge to \mvp{}. It is the 0.072\,dB mean-regret reduction of Table~\ref{tab:mvp}, analysed in Section~\ref{sec:learned}.
\end{revblock}

\begin{revblock}
\subsection{\texorpdfstring{\rev{\mvp{} with H.266 anchors and on general video}}{MVP with H.266 anchors and on general video}}
\label{app:rev_mvp_settings}
We repeat the predictor study of this appendix in three further settings: \hcmeta{} with H.266 anchors, GoPro and Adobe240. In each setting, the item prior, rates-only ridge and \mvp{} are retrained on the value labels of that setting, with the inputs, model, loss and model selection of this appendix. They are evaluated on held-out data. Regret and gain recovered (Section~\ref{sec:setup}) are measured against the menu-constrained oracle of the setting, and regret is averaged over the budgets of its frontier.

\paragraph{H.266 anchors.} The menu is the twelve-action menu of Figure~\ref{fig:rd266} (Appendix~\ref{app:billing}). Its value labels are measured on the 900 \hcmeta{} intervals with the H.266-decoded anchors. The rate inputs and the decoded-anchor Y-PSNR input of the value models come from the H.266 streams. Validation is unchanged, with five repeats of grouped five-fold cross-validation over the 32 clip groups. The frontier has 655 budgets.

\paragraph{GoPro and Adobe240.} Each dataset uses the edge-based menu of its panel in Figure~\ref{fig:general_rd} (Appendices~\ref{app:billing} and~\ref{app:general}). Its value labels are the measured values behind the oracle curve of that panel. Validation holds out one recording at a time: all sequences cut from one camera recording, with all their intervals. GoPro has 10 recordings and 1,522 intervals, and Adobe240 has 15 recordings and 4,410 intervals. Training is repeated with five seeds, and the results are means over these five repeats. The frontiers have 69 and 106 budgets.

\paragraph{Regret.} Table~\ref{tab:rev_set_regret} lists the mean regret per setting, with the H.264 result of Table~\ref{tab:mvp} as the reference row. \mvp{} has the lowest regret in three of the four settings. With H.266 anchors, the item prior is ahead of rates-only ridge, and \mvp{} has 0.053\,dB lower regret than the item prior (95\% interval $[0.030,0.087]$). On GoPro, every value model has a mean regret below 0.11\,dB and recovers at least 84\% of the oracle's gain.

\begin{table}[ht]
\centering\small
\caption{\rev{Value models retrained per setting: mean regret in dB (lower is better) and the gain recovered by \mvp{}, as defined for Table~\ref{tab:mvp}. Menus: the 25-action grid (first row, from Table~\ref{tab:mvp}), the twelve-action menu of Figure~\ref{fig:rd266} (H.266) and the edge-based menus of Figure~\ref{fig:general_rd}. Bold marks the lowest regret per row. Brackets are 95\% intervals from the group-stratified paired bootstrap of this appendix.}}
\label{tab:rev_set_regret}
\setlength{\tabcolsep}{6pt}
\begin{tabular}{l|ccc|c|c}
\toprule
Setting & \shortstack{Item\\prior} & \shortstack{Rates-only\\ridge} & \mvp{} & \shortstack{\mvp{} $-$ rates-only ridge\\{[95\% interval]}} & \shortstack{Gain\\recovered} \\
\midrule
\hcmeta{}, H.264 anchors & 0.252 & 0.220 & \textbf{0.148} & $-0.072$ $[-0.122,-0.031]$ & 79.4\% \\
\midrule
\hcmeta{}, H.266 anchors & 0.195 & 0.201 & \textbf{0.142} & $-0.059$ $[-0.088,-0.039]$ & 66.8\% \\
GoPro & 0.102 & \textbf{0.078} & 0.103 & $+0.025$ & 84.7\% \\
Adobe240 & 0.101 & 0.139 & \textbf{0.058} & $-0.082$ & 86.7\% \\
\bottomrule
\end{tabular}
\end{table}

\paragraph{Realized curves.} Figures~\ref{fig:rd} and~\ref{fig:general_rd} show \metast{}~+~\mvp{}, the realized \mvp{} allocation of Appendix~\ref{app:rev_gains}, on the menu and with the rate model of each oracle curve. In Figure~\ref{fig:rd264}, \mvp{} is trained on the twelve-action menu with H.264 anchors, following the protocol of this appendix. Figures~\ref{fig:rd266} and~\ref{fig:general_rd} use the retrained models described above, and Figure~\ref{fig:general_rd} shows the first of the five training repeats. Table~\ref{tab:rev_rd_values_mvp} gives the values at the rates of Table~\ref{tab:rd_values}.
\end{revblock}

\begin{revblock}
\subsection{\texorpdfstring{\rev{Transfer when one component changes, and the cost of labels and refitting}}{Transfer when one component changes, and the cost of labels and refitting}}
\label{app:rev_transfer}
We change one component of the system at a time on \hcmeta{} and measure the regret of the value models in each new setting. Every setting keeps the 50 clips, the 900 intervals and the grouped cross-validation of this appendix. Action values that change are measured again with the receiver of the new setting, and regret is measured against the oracle of the new setting. The changes are:
\begin{itemize}
\item \emph{Lossless edge coder.} A generic lossless coder replaces the contour codec of Appendix~\ref{app:coding}. It packs each binary map into bits and compresses them with Zstandard \citep{collet2021zstd}. In the first variant it codes the edge maps that the contour codec decodes, so the receiver inputs are identical and only the rates of the ten edge actions change. In the second variant the five dense-edge actions send the raw Canny maps coded with it, which changes their rates and values. The other actions are unchanged.
\item \emph{Second receiver checkpoint.} The edge/contour checkpoint of Appendix~\ref{app:receiver}, taken at training step 22,902, is replaced by its ancestor checkpoint at step 13,701, of the same architecture. The values of the ten edge actions change.
\item \emph{Contour-codec tolerance.} Sparse edge maps are simplified with a tolerance of $\epsilon=3.0$\,px or $6.0$\,px instead of $1.5$\,px (Appendix~\ref{app:coding}). The rates and values of the five sparse-edge actions change.
\item \emph{Learned edge extractor.} PiDiNet \citep{su2021pidinet} replaces Canny for the sparse and the dense edge maps. The rates and values of the ten edge actions change.
\item \emph{H.266 anchors.} H.266 replaces H.264 as the anchor codec, on the twelve-action menu. This is the H.266 setting of Appendix~\ref{app:rev_mvp_settings}, and all twelve actions change.
\item \emph{Input degradation.} The anchors are obtained by Gaussian blur ($13\times13$ kernel, $\sigma=1.6$) and $\times4$ decimation of the source instead of bicubic $\times\frac14$ downscaling (Appendix~\ref{app:billing}). All 25 actions change.
\end{itemize}

For each new setting, the value models are obtained in three ways. \emph{No refit} applies the models trained on the original setting to the sender-side inputs of the new setting. The original setting is the 25-action grid of Table~\ref{tab:mvp}, or the twelve-action subset of Table~\ref{tab:mvp_subset} for H.266. \emph{Refit} retrains the models on the rates and values of the new setting with the recipe of this appendix. The third way, \emph{10 labelled intervals}, keeps the unrefitted \mvp{} and corrects it with a few new labels. For each changed action, the receiver measures the new value on 10 intervals drawn from clips outside the test fold. The mean difference between these measured values and \mvp{}'s predictions on the same intervals is added to all of \mvp{}'s predictions for that action. Results average 10 random draws of the labelled intervals. Table~\ref{tab:rev_transfer_regret} reports the mean regret of \mvp{} and of the two simple value models, rates-only ridge and the item prior. The correction with 10 labelled intervals is evaluated on its last six rows.

\begin{table}[ht]
\centering\small
\caption{\rev{Mean regret (dB, lower is better) on \hcmeta{} after one component changes. Parentheses give the difference to the refitted \mvp{}. The H.266 row uses the twelve-action subset, all other rows the 25-action grid. Each entry is a mean over 630--658 budgets. In the raw-Canny row, regret is measured against the allocation that the same Lagrangian sweep (Appendix~\ref{app:allocation}) obtains from the measured values.}}
\label{tab:rev_transfer_regret}
\setlength{\tabcolsep}{3.5pt}
\begin{tabular}{l|ccc|ccc|c}
\toprule
 & \multicolumn{3}{c|}{Refit} & \multicolumn{3}{c|}{No refit} & \shortstack{10 labelled\\intervals} \\
\cmidrule(lr){2-4}\cmidrule(lr){5-7}\cmidrule(lr){8-8}
Change & \mvp{} & \shortstack{Rates-only\\ridge} & \shortstack{Item\\prior} & \mvp{} & \shortstack{Rates-only\\ridge} & \shortstack{Item\\prior} & \mvp{} \\
\midrule
Lossless edge coder, & 0.159 & 0.235 & 0.272 & 0.168 & 0.259 & 0.272 & -- \\
same maps &  & ($+0.077$) & ($+0.114$) & ($+0.010$) & ($+0.100$) & ($+0.114$) &  \\[3pt]
Lossless edge coder, & 0.162 & 0.245 & 0.268 & 0.163 & 0.257 & 0.273 & -- \\
raw Canny dense maps &  & ($+0.083$) & ($+0.106$) & ($+0.001$) & ($+0.095$) & ($+0.111$) &  \\[3pt]
Second receiver & 0.170 & 0.234 & 0.263 & 0.181 & 0.271 & 0.274 & 0.169 \\
checkpoint &  & ($+0.064$) & ($+0.093$) & ($+0.011$) & ($+0.101$) & ($+0.104$) & ($-0.001$) \\[3pt]
Contour-codec tolerance & 0.145 & 0.205 & 0.271 & 0.159 & 0.271 & 0.275 & 0.148 \\
3.0\,px &  & ($+0.060$) & ($+0.126$) & ($+0.014$) & ($+0.126$) & ($+0.130$) & ($+0.003$) \\[3pt]
Contour-codec tolerance & 0.139 & 0.203 & 0.263 & 0.226 & 0.427 & 0.385 & 0.142 \\
6.0\,px &  & ($+0.064$) & ($+0.125$) & ($+0.088$) & ($+0.288$) & ($+0.246$) & ($+0.004$) \\[3pt]
Learned edge extractor & 0.165 & 0.288 & 0.358 & 0.233 & 0.575 & 0.403 & 0.200 \\
 &  & ($+0.124$) & ($+0.193$) & ($+0.068$) & ($+0.410$) & ($+0.238$) & ($+0.035$) \\[3pt]
H.266 anchors & 0.142 & 0.201 & 0.195 & 0.421 & 0.534 & 0.278 & 0.196 \\
 &  & ($+0.059$) & ($+0.053$) & ($+0.279$) & ($+0.392$) & ($+0.137$) & ($+0.054$) \\[3pt]
Blur and $\times4$ decimation & 0.098 & 0.177 & 0.164 & 1.064 & 0.884 & 0.981 & 0.141 \\
 &  & ($+0.079$) & ($+0.066$) & ($+0.966$) & ($+0.786$) & ($+0.883$) & ($+0.043$) \\
\bottomrule
\end{tabular}
\end{table}

Without refitting, \mvp{} stays within 0.02\,dB of a refit after the coder change and within 0.09\,dB after the checkpoint, tolerance and extractor changes. In these rows it also has lower regret than both unrefitted simple models. With 10 labelled intervals per changed action, \mvp{} comes within 0.02\,dB of a refit after the checkpoint and tolerance changes. A new anchor codec or input degradation changes the value of every action. Like a new dataset (Appendix~\ref{app:rev_mvp_settings}), it needs new value labels and a refit. In these two rows, 10 labelled intervals per action close most of the gap to a refit. After a refit, \mvp{} has the lowest regret of the three value models in every row, 0.06--0.12\,dB below rates-only ridge.

\begin{table}[ht]
\centering\small
\caption{\rev{Cost of value labels and of refitting \mvp{} on \hcmeta{}. The refit is timed on the second-checkpoint setting (25 actions, 900 intervals) and includes epoch selection and the two simple models.}}
\label{tab:rev_transfer_cost}
\setlength{\tabcolsep}{4pt}
\begin{tabular}{l|l}
\toprule
Step & Cost \\
\midrule
One value label: the measured value of one action on one interval & 1 receiver pass \\
Labels for the second checkpoint: 10 edge actions $\times$ 900 intervals & 9,000 receiver passes \\
Labels for H.266 anchors: 12 actions $\times$ 900 intervals & 10,800 receiver passes \\
10 labelled intervals per edge action, checkpoint change & 100 receiver passes \\
Complete refit of \mvp{} (10,433 parameters) & about 4 CPU-minutes on one thread, \\
 & or 2.6 GPU-minutes on one RTX 5090 \\
\bottomrule
\end{tabular}
\end{table}

\paragraph{Cost of labels and refitting.} Table~\ref{tab:rev_transfer_cost} lists the cost of new value labels and of a refit. A receiver pass is the reconstruction of one interval with one action, and its time is given in Appendix~\ref{app:receiver}. Labels are computed offline, once per receiver and action menu, and a new receiver needs labels only for the actions it scores.
\end{revblock}
\makeatletter
\par\begingroup\let\@elt\relax\edef\@tempa{\@botlist\@deferlist\@dbldeferlist}%
\ifx\@tempa\@empty\else\newpage\fi\endgroup
\makeatother

\begin{revblock}
\subsection{\texorpdfstring{\rev{Receivers of other architectures}}{Receivers of other architectures}}
\label{app:rev_arch}
We repeat the evaluation of Table~\ref{tab:mvp} with two generative restoration models of other architectures as receivers, each with two checkpoints as for our receiver (Appendix~\ref{app:receiver}), one for 2D skeleton and 3D-pose views and one for edge views. Our receiver is based on DOVE \citep{chen2025dove}, a one-step video diffusion transformer with full 3D attention. SeedVR2-3B \citep{wang2026seedvr2} is a one-step diffusion transformer for video restoration, with window attention and its own video VAE. As in our receiver, this VAE encodes each metadata map as a separate latent view, whose tokens join the video tokens in every attention window at the same positions, with no new parameters. Stream-DiffVSR \citep{shiu2026streamdiffvsr} is a 2D UNet diffusion model built on the Stable Diffusion $\times4$ upscaler. It restores the frames one by one, links them with an auto-regressive temporal guidance ControlNet and takes four denoising steps per frame. Its input is a latent image, not a token sequence, so each metadata view is pixel-unshuffled to the latent resolution and enters as extra input channels of its first convolution.

Both models are trained only on SportsSloMo clips from the training data of our receiver, with the same input, metadata views and optimizer settings and up to 24,000 training windows per checkpoint. All tests use the 900 \hcmeta{} intervals, and the evaluation of all 25 actions follows Table~\ref{tab:mvp}. \emph{Retrained} fits \mvp{} to the values of the new receiver, \emph{not retrained} applies the \mvp{} of Table~\ref{tab:mvp} unchanged, and \emph{no metadata} is the best uniform action among the five anchors-only actions (Table~\ref{tab:rev_gain_mean}).

\begin{table}[ht]
\centering\small
\caption{\rev{Receivers of other architectures on \hcmeta{} (25 actions, each receiver's own values): Average PSNR in dB, mean over 658 budgets set for each receiver as in Table~\ref{tab:mvp}, with the gain over no metadata in parentheses. The first column matches Table~\ref{tab:rev_gain_mean}.}}
\label{tab:rev_arch}
\setlength{\tabcolsep}{5pt}
\begin{tabular}{l|ccc}
\toprule
 & Our receiver & SeedVR2-3B & Stream-DiffVSR \\
\midrule
No metadata & 29.058 & 28.274 & 24.991 \\
Best uniform action & 29.862 ($+0.804$) & 28.969 ($+0.695$) & 25.943 ($+0.952$) \\
Oracle (upper bound) & 30.850 ($+1.792$) & 29.842 ($+1.568$) & 27.085 ($+2.094$) \\
\mvp{}, retrained & 30.702 ($+1.644$) & 29.695 ($+1.421$) & 26.679 ($+1.688$) \\
\mvp{}, not retrained & -- & 29.627 ($+1.353$) & 26.187 ($+1.196$) \\
\midrule
Retraining \mvp{}, one CPU thread & 4.1 minutes & 4.1 minutes & 4.2 minutes \\
Fine-tuning the two checkpoints & -- & 89 A100 GPU-hours & 87 RTX 5090 GPU-hours \\
\bottomrule
\end{tabular}
\end{table}

Table~\ref{tab:rev_arch} shows that adaptive allocation remains effective with both receivers. With every receiver, metadata raises the best uniform action by 0.70--0.95\,dB. Retrained \mvp{} allocation is 0.84, 0.73 and 0.74\,dB above the best uniform action with our receiver, SeedVR2-3B and Stream-DiffVSR, and reaches most of the oracle's gain. How much retraining adds depends on the architecture. SeedVR2-3B and our receiver are both video diffusion transformers, and with SeedVR2-3B the \mvp{} of Table~\ref{tab:mvp} gains 1.35\,dB without retraining and 1.42\,dB after retraining. Stream-DiffVSR is a UNet and values the actions differently from our receiver. There, the \mvp{} of Table~\ref{tab:mvp} still gains 1.20\,dB without retraining, above the 0.95\,dB of the best uniform action, so it transfers in part. After retraining, the gain rises to 1.69\,dB. Retraining takes about 4 minutes on one CPU thread, against about 90 GPU-hours to fine-tune each new receiver.
\end{revblock}

\revnumbersend

\section{Baselines and evaluation protocol}
\label{app:baselines}
\paragraph{Two-stage baselines.} Following the composed-baseline convention of Zooming SlowMo, the VFI stage runs first on the LR anchor sequence (producing the seven interior LR frames of each interval at $320\times180$), and the VSR stage runs on the resulting nine-frame LR sequence, including the anchors, to produce the nine HR frames. The official checkpoints are Super SloMo, DAIN, AMT-S (GoPro-trained), EDVR (REDS, large model), BasicVSR (REDS4) and the official DOVE Stage-1 model; bicubic upsampling is the trivial VSR stage. The DOVE Stage-1 baseline uses the officially released weights through a verified port of its inference path.

\paragraph{One-stage baselines.} Zooming SlowMo, TMNet, VideoINR, MoTIF and BF-STVSR (with and without $\mathcal{L}_{\mathrm{RAFT}}$, the flow-supervision loss that uses RAFT \citep{teed2020raft} during training) with their official checkpoints, run through the BF-STVSR evaluation harness on our interval lists. Under the center protocol (sampling indices $[0,0,4,8,8]$), Zooming SlowMo produces positions 0, 4 and 8; its frame 0 is its own $\times4$ super-resolution of the anchor. It therefore supports Center, the mean of frames 0 and 4, but not Average over frames 0--7. 

\paragraph{Metrics.} PSNR on the BT.601 luma channel without border crop; SSIM \citep{wang2004ssim} with the MATLAB-style Gaussian window on the luma channel after a 5-pixel border crop; both from the BF-STVSR metric implementation. Average is the mean over frames 0--7 of an interval and Center the mean of frames 0 and 4; a shared frame 8 is scored as frame 0 of the next interval, while the final boundary frame is not scored. Incomplete trailing intervals are excluded. Average results pool the distinct scored frames within a dataset (SportsSloMo and Pexels together for \hcmeta{}). The 1,522 complete GoPro intervals and 4,410 Adobe240 intervals therefore score 12,176 and 35,280 frames, respectively.

\paragraph{Training data of the compared methods.} The baselines are used as released: VideoINR, MoTIF and BF-STVSR are trained on Adobe240; Zooming SlowMo and TMNet on Vimeo-90K \citep{xue2019vimeo}; EDVR and BasicVSR on REDS \citep{nah2019reds}; AMT-S on GoPro; Super SloMo on Adobe240; DAIN on Vimeo-90K; DOVE on its own real-world VSR corpus.

\section{Complete experimental results}
\label{app:tables}
The complete baseline comparison and metadata ablation are in main-text Tables~\ref{tab:main} and~\ref{tab:ablation}. Table~\ref{tab:rd_values} below tabulates the rate--distortion readings, and Table~\ref{tab:rates} lists all uniform actions.

\begin{table}[ht]
\centering\small
\caption{Values behind Figures~\ref{fig:rd} and~\ref{fig:gopro} (PSNR Average in dB; rate in KB per interval). \metast{} Oracle is the exact optimum within each fixed menu and stated sequence rate model, interpolated at the baseline's rate; H.264 direct values are interpolated, H.266 direct values are measured points (rate in parentheses).}
\label{tab:rd_values}
\scriptsize\setlength{\tabcolsep}{2.5pt}
\begin{tabular}{c|cccc||c|cccc||c|ccc}
\toprule
\multicolumn{5}{c||}{\hcmeta{}, H.264} & \multicolumn{5}{c||}{\hcmeta{}, H.266} & \multicolumn{4}{c}{GoPro, H.264} \\
KB & BF & AMT & \shortstack{\metast{}\\Oracle} & direct & KB & BF & AMT & \shortstack{\metast{}\\Oracle} & direct & KB & BF & AMT & \shortstack{\metast{}\\Oracle} \\
\midrule
0.80 & 26.63 & 26.72 & -- & -- & 0.21 & 24.32 & 24.32 & 24.7 & -- & 2.24 & 27.67 & 26.97 & 24.23 \\
1.18 & 27.18 & 27.21 & 28.07 & -- & 0.35 & 25.47 & 25.50 & 25.9 & -- & 3.07 & 28.15 & 27.24 & 25.46 \\
1.76 & 27.69 & 27.63 & 28.84 & -- & 0.65 & 26.53 & 26.51 & 27.0 & 26.6 (0.75) & 4.08 & 28.56 & 27.44 & 26.49 \\
2.60 & 28.13 & 27.93 & 29.56 & -- & 1.23 & 27.47 & 27.30 & 28.3 & 28.1 (1.24) & 5.29 & 28.88 & 27.58 & 27.48 \\
3.77 & 28.51 & 28.15 & 30.23 & 26.5 & 2.04 & 28.07 & 27.72 & 29.2 & 29.6 (2.0) & 7.68 & 29.27 & 27.71 & 28.79 \\
5.30 & 28.79 & 28.29 & 30.79 & 28.6 & 3.73 & 28.64 & 28.03 & 30.3 & 32.1 (3.9) & 9.69 & 29.47 & 27.77 & 29.56 \\
8.08 & 29.05 & 28.39 & 31.39 & 31.1 &  &  &  &  &  & 13.28 & 29.66 & 27.82 & 30.57 \\
10.89 & 29.18 & 28.43 & 31.72 & 32.4 &  &  &  &  &  & 17.68 & 29.77 & 27.84 & 31.07 \\
17.66 & 29.30 & 28.45 & 32.20 & 34.9 &  &  &  &  &  & 24.94 & 29.84 & 27.85 & 31.31 \\
 &  &  &  &  &  &  &  &  &  & 33.97 & 29.89 & 27.87 & 31.41 \\
\bottomrule
\end{tabular}
\end{table}

\raggedbottom
\revnumbersbegin

\begin{revblock}
Table~\ref{tab:rev_rd_values_mvp} gives the values of the \metast{}~+~\mvp{} curves of Figures~\ref{fig:rd} and~\ref{fig:gopro} (Appendix~\ref{app:rev_mvp_settings}) at the rates of Table~\ref{tab:rd_values}. \metast{}~+~\mvp{} takes each rate as its budget.

\begin{table}[ht]
\centering\small
\caption{\rev{\metast{}~+~\mvp{} at the rates of Table~\ref{tab:rd_values} (PSNR Average in dB; rate in KB per interval). \mvp{}~$-$~BF is the difference to BF-STVSR~+~$\mathcal{L}_{\mathrm{RAFT}}$ (column BF of Table~\ref{tab:rd_values}, same row). Brackets are 95\% intervals from the group-stratified paired bootstrap of Appendix~\ref{app:mvp}.}}
\label{tab:rev_rd_values_mvp}
\footnotesize\setlength{\tabcolsep}{5pt}
\begin{tabular}{c|c@{\hspace{7pt}}c||c|c@{\hspace{7pt}}c@{\hspace{7pt}}c||c|c@{\hspace{7pt}}c}
\toprule
\multicolumn{3}{c||}{\hcmeta{}, H.264} & \multicolumn{4}{c||}{\hcmeta{}, H.266} & \multicolumn{3}{c}{GoPro, H.264} \\
KB & \shortstack{\metast{}\\+ \mvp{}} & \shortstack{\mvp{}\\$-$ BF} & KB & \shortstack{\metast{}\\+ \mvp{}} & \shortstack{\metast{}\\Oracle} & \shortstack{\mvp{} $-$ BF\\{[95\% interval]}} & KB & \shortstack{\metast{}\\+ \mvp{}} & \shortstack{\mvp{}\\$-$ BF} \\
\midrule
0.80 & -- & -- & 0.21 & 24.55 & 24.66 & $+0.22$ $[-0.10,+0.28]$ & 2.24 & 24.14 & $-3.53$ \\
1.18 & 28.00 & $+0.82$ & 0.35 & 25.82 & 25.87 & $+0.35$ $[+0.25,+0.46]$ & 3.07 & 25.28 & $-2.87$ \\
1.76 & 28.64 & $+0.96$ & 0.65 & 26.80 & 27.01 & $+0.27$ $[-0.02,+0.47]$ & 4.08 & 26.37 & $-2.19$ \\
2.60 & 29.34 & $+1.21$ & 1.23 & 28.10 & 28.29 & $+0.63$ $[+0.36,+0.99]$ & 5.29 & 27.40 & $-1.48$ \\
3.77 & 30.03 & $+1.53$ & 2.04 & 28.89 & 29.18 & $+0.82$ $[+0.28,+1.28]$ & 7.68 & 28.62 & $-0.66$ \\
5.30 & 30.59 & $+1.80$ & 3.73 & 30.14 & 30.28 & $+1.50$ $[+0.91,+2.07]$ & 9.69 & 29.43 & $-0.04$ \\
8.08 & 31.21 & $+2.15$ &  &  &  &  & 13.28 & 30.52 & $+0.86$ \\
10.89 & 31.56 & $+2.37$ &  &  &  &  & 17.68 & 31.06 & $+1.30$ \\
17.66 & 32.02 & $+2.72$ &  &  &  &  & 24.94 & 31.30 & $+1.46$ \\
 &  &  &  &  &  &  & 33.97 & 31.38 & $+1.49$ \\
\bottomrule
\end{tabular}
\end{table}
\end{revblock}

\revnumbersend

\section{The H.266 setting}
\label{app:h266}
H.266/vvenc uses the anchor and direct-compression settings in Appendix~\ref{app:billing}. Baselines and \metast{} receive the corresponding decoded anchors; sparse metadata is interpolated from those anchors and the transmitted source maps. Figure~\ref{fig:rd266} and Table~\ref{tab:rd_values} report the resulting comparison. The \metast{} oracle spans 0.13--58.5\,KB per interval (23.3--33.1\,dB). The strong direct-compression curve narrows the rate range where the reconstruction interface is preferable, while metadata allocation remains above the pixel-only STVSR curves in the plotted range.

\section{General video: menu and rate--distortion}
\label{app:general}

On GoPro, \metast{}'s frontier begins at 2.2\,KB per interval with the cheapest action (one 25\%-density map on QP-39 anchors, 24.1\,dB) and is below BF-STVSR until about 10\,KB because the anchor ladder of its menu has a large gap between QP 39 (493\,B per interval) and QP 25 (4,081\,B) and no pose or skeleton family is available to fill the low-rate range cheaply. Above 10\,KB sparse-edge actions dominate and the lead grows to 1.5\,dB. On Adobe240 (Figure~\ref{fig:adobe}) the menu also contains anchors-only actions at QP 20--29 and a one-map action at QP 39, so the frontier starts at 1.8\,KB per interval; between 2 and 7\,KB it is 0.4--0.7\,dB below BF-STVSR, 0.2\,dB below at 9\,KB, ahead from about 11\,KB and 0.3\,dB ahead at the top of the range. The GoPro menu contains no anchors-only action; adding one, as on Adobe240 and \hcmeta{}, extends the frontier to lower rates.

\section{Contours as transmitted metadata}
\label{app:contour}
Human contours are a representation family in \hcmeta{} and Figure~\ref{fig:framework}, evaluated separately from the primary 25-action grid and the twelve-action codec subset. In a fifteen-action menu with contour actions at QP 10, 18 and 25 (interior contours coded with the edge codec, 1,965\,B per interval; contours at the anchor positions extracted from the decoded anchors at no cost), the contour actions reach the frontier on 386 of 658 points but with tiny shares (at most 4.6\% of intervals) and move it by 0.005\,dB (BD-PSNR), with contour actions 2.2--2.7\,dB below edge actions at comparable rates in this implementation.

The contour experiment reuses the same polyline coding pipeline and settings as the edge maps. A more powerful codec designed specifically for object contours could better exploit boundary geometry and temporal coherence, making contour compression an important direction for improving this representation. The fixed receiver system assigns edges and contours to the same receiver configuration; contour-specific adaptation could complement improved coding.

\section{Compute}
\label{app:compute}
\leavevmode\rev{The inference of Section~\ref{sec:experiments}} ran on a machine with eight A100-40GB GPUs. The \hcmeta{} H.264 rate--distortion experiment cost about 26\,GPU-hours for the twelve \metast{} actions, 7\,GPU-hours for BF-STVSR on nine rungs and 14\,GPU-hours for AMT-S + DOVE Stage-1; the fixed-budget \metast{} rows on GoPro and Adobe240 cost 54\,GPU-hours (22,793 intervals); sparse-edge tree construction is CPU/GPU-bound at about 100\,s per 16 intervals and QP. The exact allocation of the \hcmeta{} menu takes 842\,s on 16 CPU threads with a 42\,GB peak (967\,s for the 25-action grid); the full-grid predictor study takes 1,049\,s on CPUs (838\,s for the twelve-action study). The mixed-QP validation performs 9,000 interval reconstructions across ten budgets in 2\,h\,24\,min on eight GPUs, completing 198 shard jobs. \rev{The receiver fine-tuning of Appendix~\ref{app:receiver}} ran on four A100-80GB at 16.4\,s per iteration.

\revnumbersbegin

\begin{revblock}
\subsection{\texorpdfstring{\rev{Throughput of the complete sender}}{Throughput of the complete sender}}
\label{app:rev_sender}

\paragraph{Timed sender.} We time the complete sender. For every interval it prepares all 25 actions of the primary grid (Section~\ref{sec:setup}) and selects one. Pose extraction runs on the GPU, with DWPose \citep{yang2023dwpose} for the 2D skeleton and SMPLer-X \citep{cai2023smplerx} for the 3D pose. All other steps run in parallel on the CPU cores. They extract the sparse and dense edge maps and code them with the contour codec of Appendix~\ref{app:coding}. They code the anchors at the five menu QPs and the skeleton and pose records. They render the extracted poses, compute the \mvp{} features of Appendix~\ref{app:mvp}, and run \mvp{} and the allocation of Section~\ref{sec:alloc}. For this measurement, the slow steps of the edge-map coding of Appendix~\ref{app:coding} are compiled in C, with byte-identical output.

\paragraph{Setup.} The sender is timed on a machine with eight RTX 5090 GPUs (32\,GB each) and two 64-core AMD EPYC 7742 CPUs. The input is five \hcmeta{} clips that span low to high source Canny density, at $1280\times720$ and 30 frames per second. Each clip contributes its first eight intervals, an excerpt of 2.13\,s. Before timing, the models are loaded and warmed up, and the frames are placed in memory. We time from the first raw frame to the final bitstream and report wall-clock seconds per second of video. The throughput in frames per second is 30 divided by this time. Real time needs at least 30 frames per second. With one GPU and 64 cores, the five excerpts are cycled four times into one continuous stream of 42.7\,s. With eight GPUs and 128 cores, four independent senders run side by side. Each has two GPUs, a quarter of the cores and its own copy of the excerpts, cycled six times. The four senders start together and are timed until the last one finishes. Together they process 256\,s of video, and we report their times and throughput jointly.

\begin{table}[ht]
\centering\small
\caption{\rev{Time per step and throughput of the complete sender. Times are wall-clock seconds per second of video. Pose extraction on the GPU overlaps with the CPU steps and ends first, so the total is the time of the CPU side. The CPU rows split this time by each step's share of the CPU work. The GPU row is the time the GPUs spent on pose extraction during the run.}}
\label{tab:rev_sender_time}
\begin{tabular}{lc|cc}
\toprule
 & & 1\,$\times$\,RTX 5090 & 8\,$\times$\,RTX 5090 \\
Step & Device & 64 CPU cores & 128 CPU cores \\
\midrule
Pose extraction: DWPose and SMPLer-X & GPU & 0.44 & 0.12 \\
Sparse edge maps: sparsification and contour codec & CPU & 0.09 & 0.04 \\
Dense edge maps: Canny and contour codec & CPU & 0.13 & 0.06 \\
\mvp{} features, including pose renderings & CPU & 0.27 & 0.13 \\
Anchors, records, allocation and final bitstream & CPU & 0.02 & 0.01 \\
\midrule
\multicolumn{2}{l|}{Total, GPU and CPU in parallel} & 0.52 & 0.23 \\
\midrule
\multicolumn{2}{l|}{Frames per second} & 57.8 & 128.2 \\
\bottomrule
\end{tabular}
\end{table}

\paragraph{Results.} Table~\ref{tab:rev_sender_time} gives the time of each step and the throughput. Both configurations process more than 30 frames per second. The complete sender, with pose extraction and the contour codec, therefore runs in real time on one RTX 5090 and 64 CPU cores.

\end{revblock}

\revnumbersend

\section{Extended related work}
\label{app:related}

\textbf{Frame interpolation and video super-resolution.} Video frame interpolation estimates motion between anchors and synthesizes intermediate frames, with kernel-based \citep{niklaus2017sepconv,lee2020adacof}, flow-based \citep{jiang2018superslomo,bao2019dain,xu2019qvi,sim2021xvfi,huang2022rife,kong2022ifrnet,reda2022film,li2023amt} and attention-based \citep{choi2020cain,zhang2023emavfi} estimators; diffusion models have recently been used to synthesize plausible in-betweens over long gaps \citep{danier2024ldmvfi,jain2024vidim,wang2025geninbetween}, and human-centric benchmarks and keyframe interpolators with 2D and 3D pose guidance target the articulated motion that makes sports video hard \citep{chen2024sportsslomo,guo2025chki}. Video super-resolution aggregates temporal evidence with dynamic filters, back-projection, deformable alignment, recurrent propagation and transformers \citep{jo2018duf,haris2019rbpn,wang2019edvr,tian2020tdan,chan2021basicvsr,chan2022basicvsrpp,liang2022rvrt,shi2022psrt,liang2024vrt}, and real-world variants train on synthetic degradation pipelines \citep{wang2021realesrgan,zhang2021bsrgan,chan2022realbasicvsr}. Composing an interpolator with a super-resolver is the classic two-stage STVSR baseline \citep{xiang2020zooming}, which we evaluate with Super SloMo, DAIN and AMT-S followed by bicubic upsampling, EDVR, BasicVSR or DOVE.

\textbf{Space-time video super-resolution.} One-stage networks share spatio-temporal features across both tasks \citep{xiang2020zooming,haris2020starnet,xu2021tmnet,geng2022rstt,huang2024safa}, and continuous formulations decode arbitrary scales and times from implicit neural representations \citep{chen2022videoinr,chen2023motif}; BF-STVSR combines B-spline temporal mapping with Fourier spatial features and is the strongest published method on the GoPro and Adobe240 protocol we adopt \citep{kim2025bfstvsr}. Methods in this line optimize the map from received pixels to output video under a fixed interface; \metast{} changes what is presented to the receiver and uses these methods, run on the same anchors, as its pixel-only comparison.

\textbf{Generative and one-step diffusion restoration.} Latent diffusion \citep{rombach2022ldm} extended to video \citep{ho2022vdm,blattmann2023svd,yang2024cogvideox} provides priors that synthesize detail only weakly present in the input. For super-resolution, StableSR and ResShift adapt image diffusion priors \citep{wang2024stablesr,yue2023resshift}, and distillation and consistency training compress sampling to a single step \citep{song2023consistency,yin2024dmd,wang2024sinsr,wu2024osediff}. Video restorers add temporal consistency through motion guidance, text-to-video priors or long-range attention \citep{zhou2024upscaleavideo,yang2024mgldvsr,xie2025star,wang2025seedvr}; DOVE adapts CogVideoX-2B to one-step real-world VSR \citep{chen2025dove} and provides the architecture we adapt for STVSR. Such receivers remain ambiguous where the anchors carry no evidence, which is the gap that transmitted metadata fills.

\textbf{Guided restoration and structure-conditioned generation.} Structural side information has long improved super-resolution when it is available at the receiver: semantic feature transforms \citep{wang2018sftgan}, gradient guidance \citep{ma2020spsr} and reference images \citep{zhang2019srntt,yang2020ttsr}. Diffusion models accept edges, depth, segmentation or pose through control branches \citep{zhang2023controlnet,mou2024t2iadapter}, and pose-driven human animation conditions video generation on skeletons or SMPL renderings \citep{hu2024animateanyone,xu2024magicanimate,zhu2024champ}. These guidance interfaces generally do not optimize a shared transmission budget; \metast{} treats every structural cue as a transmitted, byte-counted stream whose value must be predicted before it is sent, and it fuses the cues through the receiver's own VAE and attention rather than a modality-specific branch.

\textbf{Rate allocation, side information and generative compression.} Rate--distortion optimization allocates bits among coding decisions by Lagrangian or dynamic-programming search \citep{shoham1988bitalloc,ortega1998rd,sullivan1998rdo}, scalable coding prices enhancement layers on top of a base stream \citep{schwarz2007svc}, and second-generation and vertex-based schemes code contours instead of pixels \citep{kunt1985second,schuster1998vertex,yang2026contour}. Learned codecs optimize rate and distortion end to end \citep{balle2017endtoend,balle2018hyperprior,lu2019dvc,li2021dcvc}, and generative codecs trade distortion for realism at very low rates, down to text and sketch descriptions decoded by diffusion models \citep{agustsson2019gancomp,mentzer2020hific,blau2018perception,blau2019rdp,lei2023textsketch,careil2024perco}. Video coding for machines and joint source--channel coding likewise adapt what is transmitted to the consumer of the signal \citep{duan2020vcm,bourtsoulatze2019djscc}. \metast{} combines standard anchors and heterogeneous metadata, allocating bytes by their learned reconstruction value to a fixed receiver system.

\textbf{Metadata for super-resolution and frame interpolation.} The rate--distortion study of MetaSR \citep{metasr2026} uses one metadata type, Canny edge maps, for image super-resolution. MetaVSR \citep{guo2026metavsr} transmits Canny edge maps as bitrate-constrained side information for generative super-resolution of compressed video, in which every frame reaches the receiver, and places the edges within each frame in the patches where the upsampled input deviates most from the source. MetaVFI \citep{li2027metavfi} transmits downscaled frames or edge maps for long-range frame interpolation between two full-resolution anchors; in its experiments, one configuration of anchor quality, metadata type and coding rate, selected by measured reconstruction quality, is applied to all clips of a corpus. \metast{} studies interval-level decisions for space--time reconstruction, in which the anchors are also spatially downsampled. Each interval takes a joint action of anchor quality, metadata type and density, with metadata types ranging from compact skeletons and body pose to edge maps of several densities. Missing frames make the temporal density of metadata a decision variable, and shared anchors couple the costs of these joint actions across neighbouring intervals. A learned value predictor estimates the value of each action for each interval from source and encoder statistics, without running the receiver, and guides the allocation over the whole sequence.

\textbf{Value of information and adaptive acquisition.} Value-of-information methods price observations by their expected benefit \citep{weiss2013voi}; adaptive acquisition learns policies with set encoders, partial VAEs or conditional mutual information \citep{shim2018afa,ma2019eddi,covert2023dfs,gadgil2024cmi}. \metast{} applies this principle to source representations, learning their value from a fixed receiver system's response and using listwise supervision \citep{cao2007listnet} to guide budgeted transmission.

\revnumbersbegin
\begin{revblock}
\section{\texorpdfstring{\rev{Other tasks: frame interpolation and video super-resolution}}{Other tasks: frame interpolation and video super-resolution}}
\label{app:rev_tasks}
The sender--receiver framework also applies to other reconstruction tasks. In frame interpolation, the anchors keep full resolution and only time is reconstructed. MetaVFI \citep{li2027metavfi} studies this simpler setting, with downscaled frames or edge maps as metadata and, in its experiments, one configuration for all clips of a corpus. \metast{} reconstructs space and time jointly and chooses, for each interval, among heterogeneous metadata types and anchor qualities by their predicted value (Appendix~\ref{app:related}). This section reports video super-resolution, with one fixed metadata configuration for all intervals.

\begin{table}[ht]
\centering\small
\caption{\rev{$\times4$ video super-resolution on \hcmeta{} (900 intervals, every frame observed at low resolution). The budget is the size of the losslessly coded low-resolution frames (435,944 bytes per interval pooled). PSNR is Average PSNR. Lower LPIPS and DISTS are better.}}
\label{tab:rev_task_vsr}
\setlength{\tabcolsep}{5pt}
\begin{tabular}{l|r|ccc}
\toprule
Method & Bytes per interval & PSNR (dB) & LPIPS & DISTS \\
\midrule
EDVR & 435,944 & 36.73 & 0.1021 & 0.0723 \\
BasicVSR & 435,944 & 36.93 & 0.0995 & 0.0698 \\
\metast{} without metadata & 435,944 & 35.64 & 0.0882 & 0.0545 \\
\metast{} + coded edge maps of every frame & 425,153 & 35.99 & 0.0835 & 0.0501 \\
\metast{} + lossless edge maps of every frame & 576,720 & 36.34 & 0.0782 & 0.0483 \\
\midrule
Coded edge maps $-$ without metadata & & $+0.35$ & $-0.0047$ & $-0.0044$ \\
\bottomrule
\end{tabular}
\end{table}

\paragraph{Video super-resolution.} The task is $\times4$ super-resolution on the 900 \hcmeta{} intervals. All nine frames of an interval are observed at $320\times180$, downscaled as the anchors are (Appendix~\ref{app:billing}). The initial video estimate is the bilinear upsampling of the nine decoded low-resolution frames. For this input layout, we fine-tune the edge/contour checkpoint of Appendix~\ref{app:receiver} for 2,000 steps on clips of its own training data, once with edge maps and once without metadata. The byte budget of a clip is the size of its losslessly coded low-resolution frames, coded as the lossless anchors of Appendix~\ref{app:billing}. EDVR \citep{wang2019edvr} and BasicVSR \citep{chan2021basicvsr}, with the checkpoints of Appendix~\ref{app:baselines}, receive these frames, and so does \metast{} without metadata. \metast{} with coded edge maps sends the dense edge maps of Table~\ref{tab:rates}, one per frame. It re-codes the low-resolution frames of each clip at the finest QP for which frames and edge maps together fit the budget. The row with lossless edge maps in Table~\ref{tab:rev_task_vsr} adds the Canny maps of every frame, coded losslessly as 1-bit PNG images, to the losslessly coded low-resolution frames. Besides Average PSNR (Section~\ref{sec:setup}), we report two perceptual metrics, LPIPS \citep{zhang2018lpips} with the AlexNet backbone and DISTS \citep{ding2020dists}. Both are computed on RGB and averaged over the same frames as Average PSNR.

Within the budget, coded edge maps of every frame improve the \metast{} receiver without metadata in all three metrics (last row of Table~\ref{tab:rev_task_vsr}). With them, \metast{} has lower LPIPS and DISTS than EDVR and BasicVSR, but lower PSNR. With lossless edge maps of every frame, at 576,720 bytes per interval, LPIPS and DISTS are the lowest of all methods.\par
\end{revblock}

\revnumbersend

\end{document}